\documentclass[letterpaper]{article} 
\usepackage{aaai2027}  
\usepackage[hyphens]{url}  
\usepackage{graphicx} 
\usepackage{natbib}  
\usepackage{caption} 
\usepackage{amsmath}
\usepackage{amssymb}
\usepackage{multirow}

\title{Scale3DVG: Progressive Cross-Scale Visual-Language Alignment for Zero-Shot 3D Visual Grounding}

\author{
    Xuyang Xiang\textsuperscript{\rm 1},
    Ruizhe Zhang\textsuperscript{\rm 1},
    Meng Yang\textsuperscript{\rm 1}\corresponding,
    Gang Hua\textsuperscript{\rm 2}
}
\affiliations{
    \textsuperscript{\rm 1}Xi'an Jiaotong University, Xi'an, China\\
    \textsuperscript{\rm 2}Inspiren, New York, United States\\
    xiangxuyang@stu.xjtu.edu.cn,
    zrzzrz@stu.xjtu.edu.cn,
    mengyang@xjtu.edu.cn,
    ganghua@gmail.com
}

\begin{document}

\maketitle

\begin{abstract}

Zero-shot 3D visual grounding (3DVG) aims to localize target objects in 3D scenes by exploring relevant cues, namely, category, appearance, spatial relation, and scene context, from natural language descriptions. Existing methods often uniquely observe  language cues from a limited range of visual scale (e.g., scene, view, or instance level). This makes observed visual evidence insufficient for some language cues. To mitigate, we propose Scale3DVG, a cross-scale 3DVG framework that progressively verifies language cues using visual evidence across scene scales including scene, view, and instance. More specifically, Scale3DVG explicitly uses different language cue subsets for different visual scales, enabling each cue to receive sufficient scale evidence before final grounding. Scene-level retrieval uses category, appearance, and spatial relation cues from languages to find relevant views of the scene. View-level verification assesses all language cues using the complete view and its panoramic projection. Instance-level selection uses category, appearance, and spatial relation cues from languages to select a local mask from input images. Finally, multi-view geometry anchors the verified target in 3D scene. Extensive experiments demonstrate that, under fair OLT-based settings, our Scale3DVG significantly surpasses the previous state-of-the-art models by 7.9\% and 9.3\% with the metrics Acc@0.25 and Acc@0.50, respectively, on the benchmark ScanRefer, and by 16.6\% on the benchmark Nr3D.

\end{abstract}

\begin{links}
    \link{Code}{https://github.com/376884465com/Scale3DVG}
\end{links}

\section{Introduction}

Zero-shot 3D visual grounding (3DVG) aims to localize target objects in 3D scenes based on natural language descriptions without training or fine-tuning. It connects language understanding with 3D perception and supports applications such as robotic manipulation, human robot interaction, and augmented reality~\cite{Dai2017ScanNetR3,bakr2022look,Huang2022MVT,lu2023scaneru}. Unlike supervised methods that require training with annotated data~\cite{chen2020scanrefer,achlioptas2020referit3d,he2021transrefer3d,wang2025augrefer}, Zero-shot methods reduce the dependence on annotations and are well-suited for unseen objects, scenes, and natural language descriptions~\cite{yang2024llmgrounder,yuan2024zsvg3d,li2025seeground,xu2024vlmgrounder}.

\begin{figure}[t]
\centering
\includegraphics[width=\columnwidth]{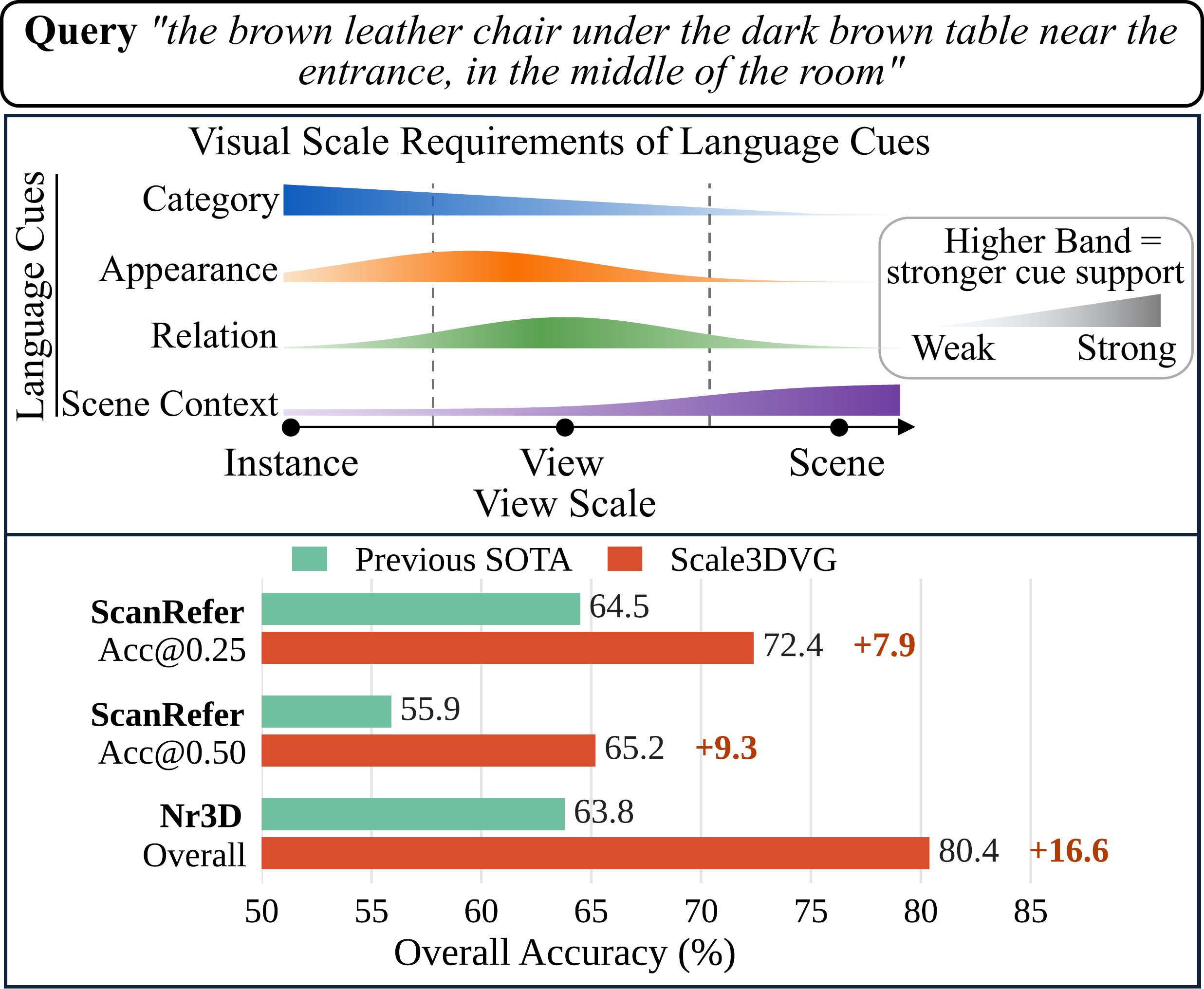}
\caption{Visual scale requirements of language cues. Scale3DVG progressively verifies language cues (category, appearance, spatial relation, and scene context) across visual scales (scene, view, and instance levels). Scale3DVG significantly surpasses the previous SOTA models OpenGround~\cite{huang2026openground} and SPAZER~\cite{jin2025spazer} on representative benchmarks ScanRefer and Nr3D.}
\label{fig:motivation}
\end{figure}

Natural language descriptions provide category, appearance, spatial relation, and scene context cues. Different cues require visual evidence at different spatial scales, motivating three levels of grounding: scene, view, and instance. As shown in Figure~\ref{fig:motivation}, in \textit{``the brown chair under the dark table near the entrance, in the middle of the room''}. The cues of ``brown chair'' and ``dark table'' can first retrieve a small set of views from the scene-level sequence. Each retrieved view is evaluated using the additional ``near entrance/middle'' cue and its panoramic projection. This view-level comparison determines which candidate view best supports the complete cue. Finally, an instance-level decision is made again based on ``brown chair'' and ``table'' for one or more masks in the selected view. Relevant cues may therefore be reused and refined across multiple scales before the final target is selected.

However, existing methods often verify language cues using a limited range of visual evidence (e.g., scene-, view-, or instance-level evidence). These methods can be broadly divided into two design paradigms: object-centric and observation-centric~\cite{liu2025survey}. Object-centric methods compress 3D scenes into object lookup tables (OLTs), and reason mainly over instance-level labels and spatial relations~\cite{yang2024llmgrounder,yuan2024zsvg3d,Yuan2025SolvingZ3}. Observation-centric methods introduce rendered views or multi-view observations, but the acquired observations are often organized around candidate instances~\cite{xu2024vlmgrounder,li2025seeground,lin2025seqvlm,huang2026openground,wang2026tab}. Recent methods further provide panoramic renderings for VLM-based selection, yet these observations are still used as shared context for an instance-level decision~\cite{jin2025spazer}. Consequently, the selected target may be locally plausible at the current evidence range, but still lie in an incorrect scene region or violate the surrounding-object relations specified by the language.

In this paper, we revisit zero-shot 3DVG from the perspective of cross-scale visual evidence alignment. We identify the issue as whether candidate decisions are made after relevant cues have sufficient visual scale support, rather than whether a method uses multiple views or reasoning steps. Scene-level retrieval may retain category-relevant views that do not satisfy the required appearance, spatial relation or scene context. Without view-level verification, a view located in the wrong room region may be selected, while subsequent instance-level evidence may not recover this error. Consequently, the pipeline may select an object that is locally plausible yet inconsistent with the complete cues.

To mitigate, we propose Scale3DVG, a cross-scale 3DVG framework that progressively verifies language cues using visual evidence from different scene scales including scene, view, and instance. Scale3DVG explicitly uses different language cue subsets for different visual scales. In this way, Scale3DVG seeks cross-scale evidence for each cue before final instance selection, reducing the risk of prematurely committing to an object that is locally plausible yet inconsistent with the complete cues.

More specifically, Scene-level retrieval uses category, appearance, and spatial relation cues from language description to find relevant views of the scene. View-level verification assesses all language cues using the complete view and its panoramic projection. Instance-level selection uses category, appearance, and spatial relation cues from languages to select a local mask from input images. Finally, multi-view geometry anchors the verified target in the 3D scene.

Extensive experiments demonstrate that, under the same OLT-based settings, our Scale3DVG significantly surpasses the previous state-of-the-art models by 7.9\% and 9.3\% with the metrics Acc@0.25 and Acc@0.50, respectively, on the benchmark ScanRefer, and by 16.6\% on the benchmark Nr3D. Even in more challenging direct-box settings (without OLT), our model's direct localization results still significantly surpass the previous state-of-the-art OLT-based model by 7.9\% with the metrics Acc@0.25 on the benchmark ScanRefer, and by 8.2\% on the benchmark Nr3D.

Our contributions are summarized as follows:
\begin{itemize}
    \item We formulate zero-shot 3DVG as cross-scale structure cue verification and identify premature decisions under insufficient visual evidence as a key failure mode.
    
    \item We propose Scale3DVG, a cross-scale grounding framework that aligns language cues with appropriate visual evidence and reduces premature candidate commitment.
    
    \item Scale3DVG achieves state-of-the-art zero-shot performance on ScanRefer and Nr3D in both more challenging direct-box and OLT-based settings.
\end{itemize}

\section{Related Work}

\subsection{Supervised 3D Visual Grounding}

Supervised 3D visual grounding learns to associate natural language descriptions with target objects in 3D scenes using annotated training data~\cite{wu2024dataefficient3v,zheng2025unifiedrs,yuan2025towardf3}. Representative methods combine 3D object representations, language encoders, and multimodal fusion to localize objects in RGB-D scans or reconstructed scenes~\cite{chen2020scanrefer,Feng2021FFL3DOG,zhao2021dvgtransformer,zhang2024crossmodal}. Later studies improve fine-grained grounding by modeling object appearance, spatial relation, views, scene context, and cross-object interactions through learned object- and scene-level representations~\cite{zhang2023multi3drefer,Wang2024G3LQ,Shi2024ViewpointAware,wang2025liba}. 

These methods show that accurate grounding benefits from jointly modeling target details and contextual relations. However, such visual--language alignment is learned from task-specific annotations and supervised adaptation, limiting direct transfer to open-vocabulary zero-shot settings.

\subsection{Zero-Shot 3D Visual Grounding}

Recent zero-shot 3DVG methods leverage general-purpose language and vision-language models to perform grounding without task-specific training or fine-tuning~\cite{liu2025viewongraph,drozdov2026z3d}. These methods can be broadly divided into two design paradigms: object-centric and observation-centric. Object-centric methods translate language cues into executable programs or spatial constraints, and reason over segmented 3D instances and their pairwise relations~\cite{yang2024llmgrounder,yuan2024zsvg3d,Yuan2025SolvingZ3}. Observation-centric methods introduce 2D visual evidence through ID-annotated scene rendering~\cite{li2025seeground}, multi-view selection~\cite{xu2024vlmgrounder,lin2025seqvlm,wang2026tab}, global-local visual comparison~\cite{jin2025spazer}, or planning-based observation acquisition~\cite{huang2026openground}. However, these pipelines generally organize cue verification around candidate instances, overlooking complete language cues across visual scales. As a result, premature candidate decisions may propagate downstream, while cues requiring other scales remain insufficiently verified.

Different from these methods, Scale3DVG treats zero-shot 3DVG as a progressive cue evaluation process across scene, view, and instance evidence. It preserves language cues throughout scene-level retrieval and view-level verification before selecting the target instance, reducing unnecessary distractor evaluation.

\section{Method}

\subsection{Overview and Problem Formulation}

\begin{figure*}[t]
\centering
\includegraphics[width=\textwidth]{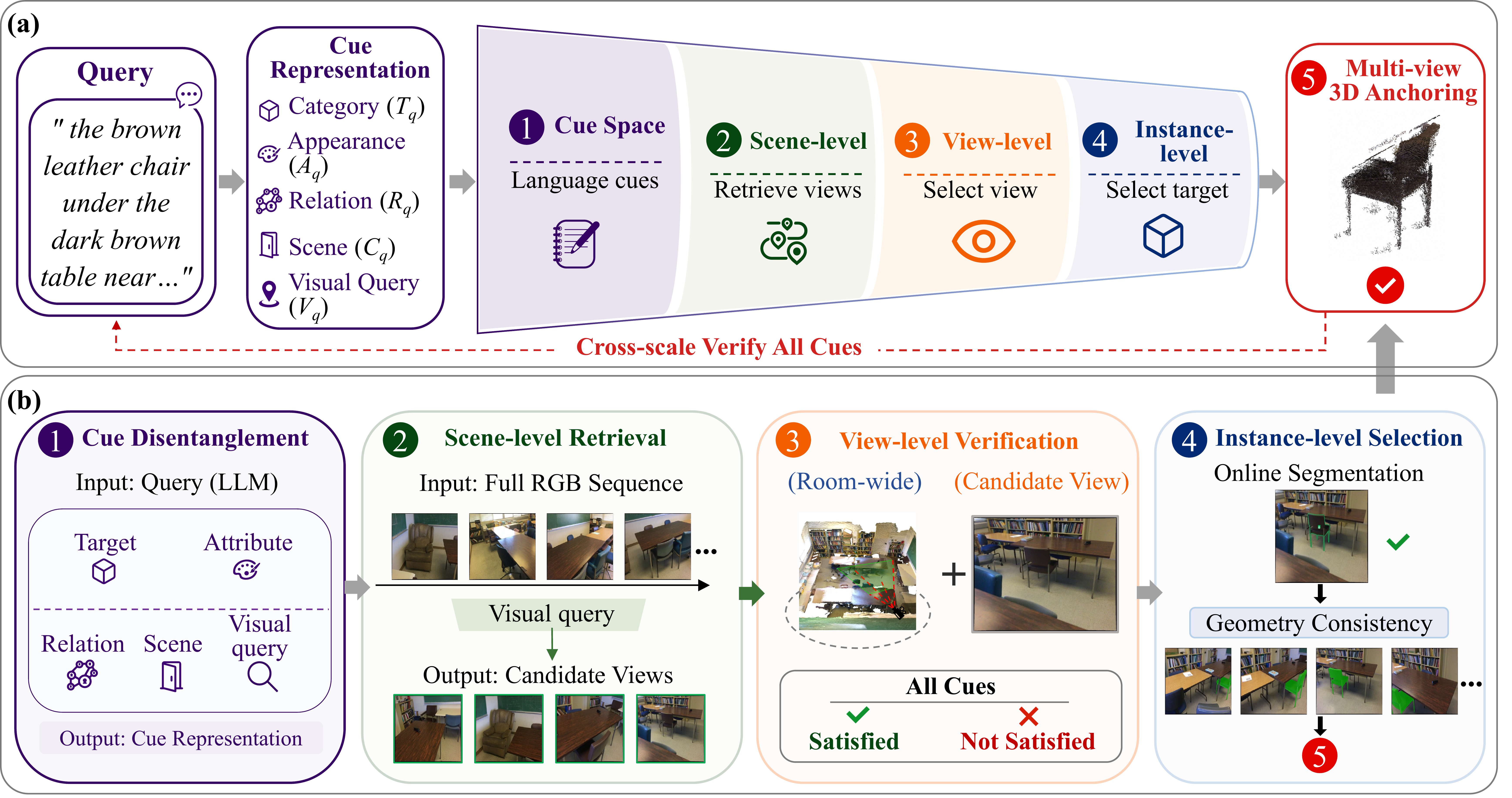}
\caption{Overview of Scale3DVG. 
(a) Progressive Cross-Scale Alignment. Scale3DVG preserves a structured cue representation and progressively verifies language cues across scene-, view-, and instance-level evidence. 
(b) Five main components. Scale3DVG consists of cue disentanglement, scene-level retrieval, view-level verification, instance-level selection, and multi-view 3D anchoring. 
Relevant cues are verified at different visual scales before multi-view geometry anchors the target in 3D scene.}
\label{fig:overview}
\end{figure*}

Given a natural language query $q$ and $N$ paired RGB-D observations $\{v_i\}_{i=1}^{N}$, our goal is to predict the 3D bounding box $\hat{B}_q$ of the single object referred to by $q$. Each observation is represented as $v_i=(I_i,D_i,K_i,E_i)$, where $I_i$, $D_i$, $K_i$, and $E_i$ denote the RGB image, depth map, camera intrinsic matrix, and camera-to-world transformation, respectively.

As illustrated in Figure~\ref{fig:overview}, Scale3DVG first parses the query into a cue representation $S_q$, which is preserved throughout the grounding process. Existing pipelines may make an intermediate candidate decision when the available observation supports only part of the query.  Scale3DVG instead distributes cue evaluation across grounding stages, so that a candidate is not judged solely from an observation that lacks the evidence required by some of language cues. As the observation scale changes, relevant cues are reused to progressively narrow the candidate space.

Scale3DVG consists of five main components: 

(I) \textbf{Cue Disentanglement} extracts the structured cue representation from the query. 

(II) \textbf{Scene-level Retrieval} identifies a high-recall set of candidate views from the observation sequence. 

(III) \textbf{View-level Verification} examines these candidates using broader visual evidence and selects a reference view. 

(IV) \textbf{Instance-level Selection} identifies the target mask in the reference view, with eligible auxiliary views used as fallbacks when necessary. 

(V) \textbf{Multi-view 3D Anchoring} uses depth, camera poses, and cross-view geometric consistency to project the selected target into 3D and produce the bounding box $\hat{B}_q$. 

Scale3DVG uses only general-purpose pretrained models, without task-specific training or fine-tuning.

\subsection{Cue Disentanglement}

A compositional query may contain target, appearance, spatial relation, and scene context. Directly compressing these cues into a single description may obscure their different roles in subsequent grounding decisions. We therefore parse a query $q$ into the structured cue representation

\begin{equation}
S_q=\{T_q,A_q,R_q,C_q,V_q\},
\end{equation}
where $T_q$ denotes the target category; $A_q$ represents appearance cues such as color, material, shape, and state; $R_q$ represents spatial relations; and $C_q$ represents scene-context cues. $V_q$ is a retrieval-oriented visual description constructed from the target, appearance, and spatial relation cues. Keeping these cues separate allows later grounding stages to reuse the cues supported by their respective visual evidence scale.

We use an LLM to parse $q$ into $S_q$ with a fixed prompt, a temperature of 0.0, and a five-field JSON schema: \texttt{target}, \texttt{attributes}, \texttt{relations},
\texttt{scene\_context}, and \texttt{visual\_query}. Fields corresponding to cues not expressed in the query are left empty. The complete prompt and output schema are provided in Supplementary Sec.~B.1.

The resulting representation is preserved and reused by later stages, preventing cues from being lost after an early instance decision.

\subsection{Scene-level Retrieval}

Scene-level Retrieval searches the full RGB sequence for views that may contain target-related evidence. Its purpose is to construct a high-recall candidate set rather than to select the target instance. The retrieval-oriented description $V_q$ combines category, appearance, and spatial relation information. Because relevant evidence may appear either within a complete frame or within a local region, Scale3DVG considers both complete frame and local-patch relevance.

Observations with missing poses or abnormal camera parameters are discarded before retrieval. For each remaining observation $v_i$, Scale3DVG computes a frame-level CLIP relevance score from its RGB image $I_i$.

\begin{equation}
s_i^{g}=\cos\left(f_I(I_i), f_T(V_q)\right),
\end{equation}
where $f_I(\cdot)$ and $f_T(\cdot)$ are the CLIP image and text encoders, respectively.

To capture locally visible evidence, we also compute a patch-level score $s_i^{l}$ by matching features from a $4\times4$ image grid with the text features of $V_q$ using Sinkhorn optimal transport, following locally aligned vision-language modeling~\cite{chen2025interpretable}. The implementation details of the local matching are provided in the supplementary material.

After mapping both scores to $[0,1]$ by $\tilde{s}=(s+1)/2$, the final retrieval score is

\begin{equation}
s_i=
\lambda\tilde{s}_i^{l}
+(1-\lambda)\tilde{s}_i^{g},
\end{equation}
where $\lambda=0.7$ balances local-region evidence and complete frame relevance. We then apply temporal non-maximum suppression in descending order of retrieval scores. Once a view is retained, the three preceding and three following sampled views are suppressed. This prevents temporally adjacent, near-duplicate observations from occupying too many positions in the candidate set and improves viewpoint diversity. We further discard views whose scores are below $\tau_{\mathrm{loc}}=0.15$ and retain at most the $K=10$
highest-scoring views. The retained views constitute the candidate set $\Omega_q$ for subsequent view-level verification.

\subsection{View-level Verification}

Scene-level Retrieval produces a high-recall candidate set, but CLIP-based semantic similarity alone cannot ensure that a retrieved view contains the referred target or provides sufficient evidence for its appearance, spatial relation, and scene context. View-level Verification therefore examines the retrieved views with complete-frame and panoramic evidence before selecting a reference view for instance-level selection.

For each candidate observation $v_i\in\Omega_q$, Scale3DVG provides a VLM with the original query $q$, the category, appearance, spatial relation, and scene context cues $\{T_q,A_q,R_q,C_q\}$, and the corresponding RGB frame. A panoramic projection with the candidate-frame region highlighted is additionally provided to expose broader scene context and spatial relations.

The VLM first checks whether the referred target is visible. A view in which the target is absent receives a score of zero. Otherwise, the VLM assigns a verification score $\rho_i\in[0,5]$ according to the view's support for the expressed appearance, reference objects, spatial relations, and scene context. When panoramic context is unavailable, only the candidate frame is used as visual input. The complete scoring rubric is provided in Supplementary Sec.~B.2.

After all candidate views are scored, Scale3DVG retains views from the three highest distinct score levels among those satisfying $\rho_i\ge\tau_{\mathrm{reason}}$, where $\tau_{\mathrm{reason}}=3.0$.  A score of 3 indicates a partial match with the expressed cues; therefore, this threshold retains views that provide at least partial support for the query. These views form the verified set $\mathcal{H}_q$. If no view reaches the threshold, the highest-scoring low-confidence views are retained as fallbacks to avoid prematurely discarding potentially useful evidence.

When multiple verified views remain, the VLM selects the view that best exposes the target and supports the complete description as the reference view $v_r$. The other scored retrieved views are retained as auxiliary views. View-level Verification
thus converts the high-recall retrieval results into a compact set of contextually consistent views for subsequent instance-level selection and 3D anchoring.

\subsection{Instance-level Selection}

After view-level verification, Scale3DVG selects a reference view $v_r$ and retains the remaining verified views as auxiliary views. An open-vocabulary segmentation model generates candidate masks in the RGB image $I_r$ of the reference view. Given these masks, the reference view, its panoramic projection, the original query $q$, and the category, appearance, and spatial relation cues $\{T_q,A_q,R_q\}$, a VLM selects the mask $M_r$ that best aligns the cues.

If no candidate mask in the initial reference view sufficiently satisfies the cues, the same selection procedure is applied to the retained auxiliary views together with their corresponding panoramic projection. The view containing the selected mask is then used as the updated reference view $v_r$. This stage produces the selected target mask $M_r$ and its corresponding reference view for subsequent 3D anchoring.

\subsection{Multi-view 3D Anchoring}

Given the selected mask $M_r$ in the reference view $v_r=(I_r,D_r,K_r,E_r)$, Scale3DVG first back-projects its valid pixels into 3D. Let $E_r=[R_r,\mathbf{t}_r;\mathbf{0}^{\top},1]$ denote the camera-to-world pose. For a mask pixel $\mathbf{u}=(u,v)$ with valid depth, its corresponding world point is

\begin{equation}
\mathbf{X}
=
R_r\left(
D_r(\mathbf{u})K_r^{-1}\bar{\mathbf{u}}
\right)
+\mathbf{t}_r,
\end{equation}
where $\bar{\mathbf{u}}=(u,v,1)^{\top}$. Back-projecting all valid pixels in $M_r$ produces the reference point cloud $\mathcal{P}_r$.

Scale3DVG then reprojects $\mathcal{P}_r$ into every other valid observation $v_j=(I_j,D_j,K_j,E_j)$. A reprojected point is retained only if it falls within the image boundary, has positive camera-frame depth, and its projected depth differs from the observed depth by no more than $\tau_{\mathrm{vis}} = 0.1m$. For the projected pixel, we require $z_{\mathrm{proj}}\le z_{\mathrm{obs}}+\tau_{\mathrm{vis}}$, where $z_{\mathrm{proj}}$ is the projected point depth and $z_{\mathrm{obs}}$ is the depth recorded in the corresponding depth map. The projections of the retained points form a geometry-guided mask prior $G_j$ in view $v_j$.

The prior $G_j$ is used to identify the corresponding target mask in each additional view. Candidate masks are back-projected into 3D and compared with the visible reference prior $G_j$ using axis-aligned 3D bounding-box IoU. Only the highest-IoU candidate satisfying the geometric threshold $\tau_{\mathrm{geo}}=0.05$ is retained, reducing interference from nearby objects and other instances of the same category.

Finally, Scale3DVG fuses the reference point cloud $\mathcal{P}_r$ with the geometry-consistent point clouds from the additional views. Centroid-guided multi-view completion is optionally applied to obtain the final target point set $\hat{\mathcal{O}}_q$. The predicted 3D bounding box is the tight axis-aligned enclosure of the fused points:

\begin{equation}
\hat{B}_q=
\left[
\min_{\mathbf{X}\in\hat{\mathcal{O}}_q}\mathbf{X},
\max_{\mathbf{X}\in\hat{\mathcal{O}}_q}\mathbf{X}
\right],
\end{equation}
where the minimum and maximum are computed independently along the three coordinate axes.

\section{Experiments}

\subsection{Experimental Settings}

\textbf{ScanRefer.}
We evaluate Scale3DVG on ScanRefer~\cite{chen2020scanrefer}, a standard 3D visual grounding benchmark that provides natural language descriptions paired with target 3D object instances. Following TAB's Unique/Multiple split~\cite{wang2026tab}, we report results on the Unique, Multiple, and Overall subsets using Acc@0.25 and Acc@0.50. Alternative Unique/Multiple splits yield identical Overall results (see supplementary). A prediction is considered correct if the 3D IoU between the predicted and ground truth boxes is at least the corresponding threshold.

\textbf{Nr3D.}
We also evaluate Scale3DVG on Nr3D~\cite{achlioptas2020referit3d}, which contains human-produced natural, free-form referring expressions with rich spatial relations, reference objects, and view-dependent descriptions. Following the official evaluation protocol, we report Overall accuracy and accuracy on the Easy, Hard, View-Dependent, and View-Independent subsets.

\textbf{Implementation details.}
Scale3DVG uses Qwen3-VL-32B~\cite{bai2025qwen3vl} for view-level verification and instance-level selection, CLIP ViT-L/14-336~\cite{Radford2021LearningTV} for scene-level retrieval, and SAM3~\cite{Carion2025SAM3S} for online 2D mask generation. Qwen3-VL-32B is used by default. We sample one RGB frame every 20 frames and discard frames with invalid poses. No model is trained or fine-tuned on the target 3DVG datasets. At inference, Scale3DVG uses only the query, posed RGB-D frames, unannotated panoramic context, and camera parameters. All thresholds and hyperparameters are fixed across datasets without benchmark-specific tuning; complete settings are provided in the supplementary material.

\textbf{Evaluation Settings.}
We report results under two evaluation settings. In the default more challenging direct-box setting, SAM3 generates masks online without ground truth boxes, object labels, external 3D proposals, or annotated candidates; ground truth is used only for evaluation. For comparison with OLT-based baselines, we also report OLT-based results by replacing SAM3 masks with Mask3D proposals on ScanRefer and ground truth proposals on Nr3D~\cite{schult2023mask3d,li2025seeground}.

Qwen3-VL-32B averages 224.0 s and 14.87 VLM calls per query. Further details are provided in the supplementary material.

\subsection{Main Results}

\begin{table*}[t]
\centering
\small
\setlength{\tabcolsep}{0.6mm}

\begin{tabular*}{\textwidth}{@{\extracolsep{\fill}}lcc|cc|cc|cc}
\hline
\multirow{2}{*}{Method} & \multirow{2}{*}{LLM/VLM} & \multirow{2}{*}{OLT} &
\multicolumn{2}{c|}{Unique} & \multicolumn{2}{c|}{Multiple} & \multicolumn{2}{c}{Overall} \\
& & & Acc@0.25 & Acc@0.50 & Acc@0.25 & Acc@0.50 & Acc@0.25 & Acc@0.50 \\
\hline
\multicolumn{9}{c}{Fully-Supervised Methods} \\
\hline
ScanRefer (ECCV~\citeyear{chen2020scanrefer}) & -- & -- & 67.6 & 46.2 & 32.1 & 21.3 & 39.0 & 26.1 \\
BUTD-DETR (ECCV~\citeyear{jain2022butddetr}) & -- & -- & 84.2 & 66.3 & 46.6 & 35.1 & 52.2 & 39.8 \\
G3-LQ (CVPR~\citeyear{Wang2024G3LQ}) & -- & -- & 88.6 & 73.3 & 50.2 & 39.7 & 56.0 & 44.7 \\
TSP3D (CVPR~\citeyear{guo2025tsp3d}) & -- & -- & 87.3 & 71.4 & 51.0 & 42.4 & 56.5 & 46.7 \\
\hline
\multicolumn{9}{c}{Zero-Shot Methods} \\
\hline
LLM-Grounder (ICRA~\citeyear{yang2024llmgrounder}) & GPT-4 turbo & -- & -- & -- & -- & -- & 17.1 & 5.3 \\
ZSVG3D (CVPR~\citeyear{yuan2024zsvg3d}) & GPT-4 turbo & Yes & 63.8 & 58.4 & 27.7 & 24.6 & 36.4 & 32.7 \\
SeeGround (CVPR~\citeyear{li2025seeground}) & Qwen2-VL-72B & Yes & 75.7 & 68.9 & 34.0 & 30.0 & 44.1 & 39.4 \\
VLM-Grounder (CoRL~\citeyear{xu2024vlmgrounder}) & GPT-4o & No & 66.0 & 29.8 & 48.3 & 33.5 & 51.6 & 32.8 \\
SeqVLM (ACM MM~\citeyear{lin2025seqvlm}) & Doubao-1.5-pro & Yes & 77.3 & 72.7 & 47.8 & 41.3 & 55.6 & 49.6 \\
SPAZER (NeurIPS~\citeyear{jin2025spazer}) & GPT-4o & Yes & 80.9 & 72.3 & 51.7 & 43.4 & 57.2 & 48.8 \\
OpenGround (ECCV~\citeyear{huang2026openground}) & GPT-4o & Yes & \underline{83.5} & \underline{75.2} & \underline{59.9} & \underline{51.2} & \underline{64.5} & \underline{55.9} \\
\textbf{Scale3DVG (ours)} & GPT-4o & No (Yes) & 84.8 (84.8) & 63.0 (80.4) & 55.1 (61.4) & 38.0 (53.8) & 66.0 (70.0) & 47.2 (63.6) \\
\textbf{Scale3DVG (ours)} & Qwen3-VL-32B & No (Yes) & \textbf{87.0} (84.8) & 65.2 (\textbf{80.4}) & 63.9 (\textbf{65.2}) & 44.3 (\textbf{56.3}) & 72.4 (\textbf{72.4}) & 52.0 (\textbf{65.2}) \\
\hline
\textbf{Gain}
& -- & --
& \textbf{+3.5} & \textbf{+5.2}
& \textbf{+5.3} & \textbf{+5.1}
& \textbf{+7.9} & \textbf{+9.3} \\
\hline
\end{tabular*}

\caption{ScanRefer results. ``OLT'' denotes the Object Lookup Table setting. For Scale3DVG, values outside and inside parentheses are more challenging direct-box and OLT-based results, respectively. The Gain row reports the improvements of the best Scale3DVG result over the best previous zero-shot method for each metric. Best previous zero-shot results are underlined.}
\label{tab:scanrefer}
\end{table*}

\begin{table*}[t]
\centering
\small
\setlength{\tabcolsep}{1mm}

\begin{tabular*}{\textwidth}{@{\extracolsep{\fill}}lcc|cccc|c}
\hline
Method & LLM/VLM & OLT & Easy & Hard & Dep. & Indep. & Overall \\
\hline
\multicolumn{8}{c}{Fully-Supervised Methods} \\
\hline
ReferIt3DNet (ECCV~\citeyear{achlioptas2020referit3d}) & -- & -- & 43.6 & 27.9 & 32.5 & 37.1 & 35.6 \\
EDA (CVPR~\citeyear{wu2023eda}) & -- & -- & 58.2 & 46.1 & 50.2 & 53.1 & 52.1 \\
BUTD-DETR (ECCV~\citeyear{jain2022butddetr}) & -- & -- & 60.7 & 48.4 & 46.0 & 58.0 & 54.6 \\
SceneVerse (ECCV~\citeyear{jia2024sceneverse}) & -- & -- & 72.5 & 57.8 & 56.9 & 67.9 & 64.9 \\
ViewSRD (ICCV~\citeyear{huang2025viewsrd}) & -- & -- & 75.3 & 64.8 & 68.6 & 70.6 & 69.9 \\
\hline
\multicolumn{8}{c}{Zero-Shot Methods} \\
\hline
ZSVG3D (CVPR~\citeyear{yuan2024zsvg3d}) & GPT-4 turbo & Yes & 46.5 & 31.7 & 36.8 & 40.0 & 39.0 \\
SeeGround (CVPR~\citeyear{li2025seeground}) & Qwen2-VL-72B & Yes & 54.5 & 38.3 & 42.3 & 48.2 & 46.1 \\
VLM-Grounder (CoRL~\citeyear{xu2024vlmgrounder}) & GPT-4o & No & 55.2 & 39.5 & 45.8 & 49.4 & 48.0 \\
SeqVLM (ACM MM~\citeyear{lin2025seqvlm}) & Doubao-1.5-pro & Yes & 58.1 & 47.4 & 51.0 & 54.5 & 53.2 \\
SPAZER (NeurIPS~\citeyear{jin2025spazer}) & GPT-4o & Yes & \underline{68.0} & 58.8 & \underline{59.9} & \underline{66.2} & \underline{63.8} \\
OpenGround (ECCV~\citeyear{huang2026openground}) & GPT-4o & Yes & 64.3 & \underline{59.3} & 59.2 & 63.1 & 61.7 \\
\textbf{Scale3DVG (ours)} & GPT-4o & No (Yes) & 71.3 (80.1) & 61.4 (72.8) & 59.4 (72.9) & 71.4 (79.2) & 66.8 (76.8) \\
\textbf{Scale3DVG (ours)} & Qwen3-VL-32B & No (Yes) & 76.5 (\textbf{86.0}) & 66.7 (\textbf{73.7}) & 69.8 (\textbf{79.2}) & 73.4 (\textbf{81.2}) & 72.0 (\textbf{80.4}) \\
\hline
\textbf{Gain}
& -- & --
& \textbf{+18.0} & \textbf{+14.4} & \textbf{+19.3} & \textbf{+15.0} 
& \textbf{+16.6} \\
\hline
\end{tabular*}

\caption{Nr3D results. ``OLT'' denotes the Object Lookup Table setting. For Scale3DVG, values outside and inside parentheses are more challenging direct-box and OLT-based results, respectively.}
\label{tab:nr3d}
\end{table*}

\noindent\textbf{Quantitative Results on ScanRefer.} As shown in Table~\ref{tab:scanrefer}, in the more challenging direct-box setting, Scale3DVG with Qwen3-VL-32B achieves 72.4\% Overall Acc@0.25 and 52.0\% Overall Acc@0.50, the best zero-shot results without an OLT on both metrics. It exceeds VLM-Grounder, the strongest previous method without an OLT, by 20.8 and 19.2 percentage points, respectively, and even surpasses OpenGround, the latest OLT-based method, by 7.9 points at Overall Acc@0.25. Scale3DVG also reaches 87.0\% and 63.9\% Acc@0.25 on the Unique and Multiple subsets; the latter indicates strong target selection when multiple objects of the target category are present.

For OLT-based evaluation, parenthesized results use the same Mask3D proposals as previous OLT-based methods. With GPT-4o, Scale3DVG reaches 70.0\% Overall Acc@0.25 and 63.6\% Overall Acc@0.50, exceeding OpenGround under the same VLM by 5.5 and 7.7 percentage points, respectively. With Qwen3-VL-32B, it reaches 72.4\% and 65.2\%, improving the previous best results by 7.9 and 9.3 percentage points. The supplementary material provides controlled comparisons using Qwen3-VL-32B across open-source baselines on ScanRefer, where Scale3DVG remains the best-performing method. Furthermore, we demonstrate using Qwen3-VL-8B that the state-of-the-art performance of Scale3DVG stems from cross-scale design, not from the VLM model. It also compares Scale3DVG with the concurrent TAB~\cite{wang2026tab} on both ScanRefer and Nr3D, with Scale3DVG maintaining its lead on both benchmarks.

\noindent\textbf{Quantitative Results on Nr3D.} As shown in Table~\ref{tab:nr3d}, in the more challenging direct-box setting, Scale3DVG with Qwen3-VL-32B achieves 72.0\% overall accuracy, the best zero-shot result without an OLT. It exceeds VLM-Grounder by 24.0 percentage points, SPAZER, the previous best zero-shot method, by 8.2 points, and OpenGround, the latest OLT-based method, by 10.3 points. Scale3DVG also obtains the best zero-shot results on all four subsets: 76.5\% on Easy, 66.7\% on Hard, 69.8\% on View-Dependent, and 73.4\% on View-Independent expressions.

For OLT-based evaluation, parenthesized results use the same ground-truth object proposals as previous methods. With GPT-4o, Scale3DVG reaches 76.8\% overall accuracy, exceeding SPAZER, the strongest previous OLT-based method using GPT-4o, by 13.0 percentage points. With Qwen3-VL-32B, it reaches 80.4\%, improving the previous best OLT-based result by 16.6 percentage points.

\begin{figure*}[t]
\centering
\includegraphics[width=\textwidth]
{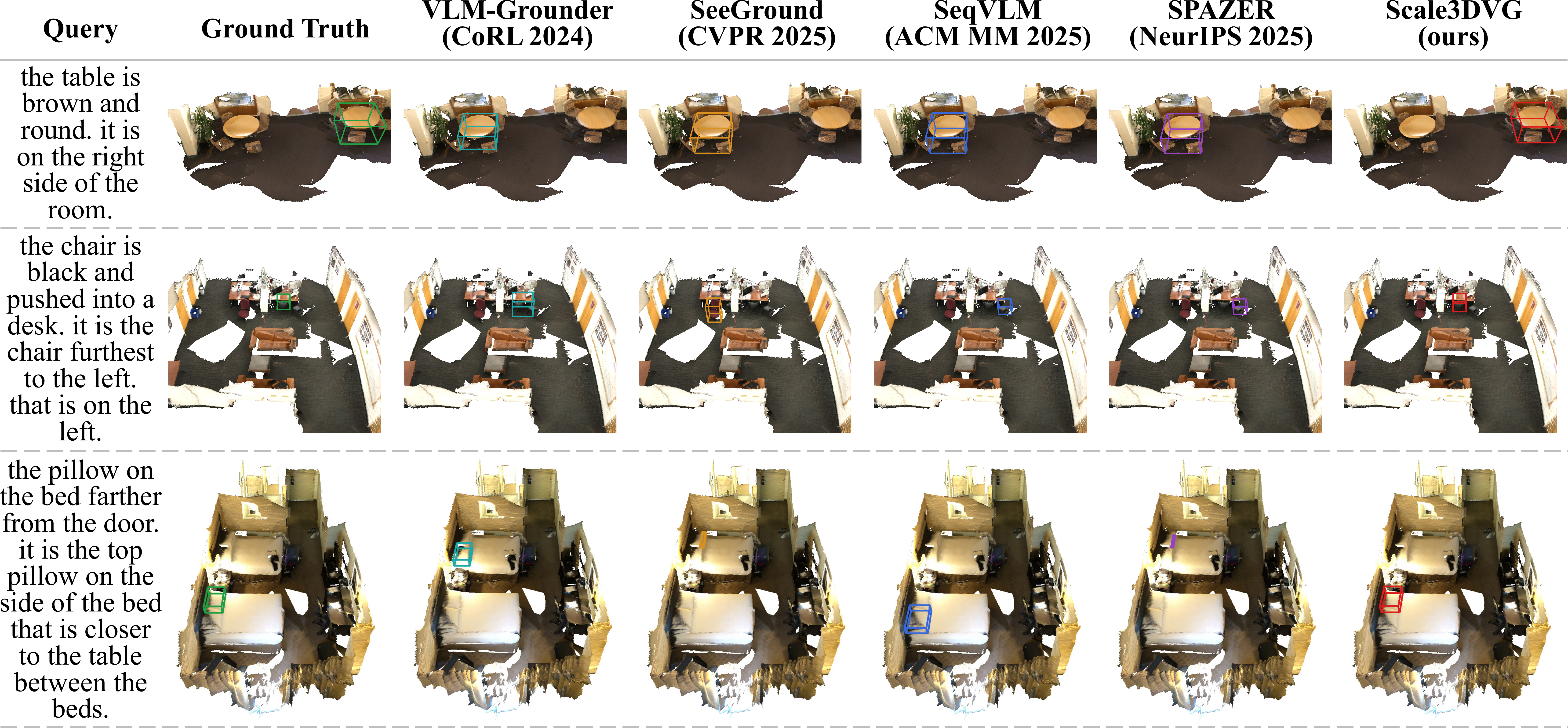}
\caption{Qualitative comparison with representative zero-shot 3DVG methods on ScanRefer. The examples contain same-category distractors, spatial relations, or incomplete single-view evidence. Scale3DVG more reliably identifies the referred target by progressively verifying language cues with scene-, view-, and instance-level visual evidence.}
\label{fig:qual_comparison}
\end{figure*}

\noindent\textbf{Qualitative Results.} 
We provide qualitative comparisons on ScanRefer. Figure~\ref{fig:qual_comparison} presents representative comparisons. The examples involve same-category distractors, spatial relations, and incomplete evidence in individual views. Existing methods may localize a semantically plausible object but fail to satisfy the complete language cues. In contrast, Scale3DVG progressively verifies the relevant cues across scene-, view-, and instance-levels, leading to more reliable target selection and 3D localization.

\begin{table}[t]
\centering
\small
\setlength{\tabcolsep}{3pt}

\begin{tabular*}{\columnwidth}{@{\extracolsep{\fill}}p{0.58\columnwidth}cc}
\hline
Variant & Acc@0.25 & Acc@0.50 \\
\hline
w/o Cue Disentanglement & 62.8 & 44.4 \\
w/o $S_q$ in Scene-level Retrieval & 69.2 & 50.4 \\
w/o $S_q$ in View-level Verification & 70.0 & 50.0 \\
w/o $S_q$ in Instance-level Selection & 70.8 & 50.4 \\
w/o View-level Verification & 60.0 & 44.0 \\
w/o Auxiliary-view Fallback & 71.2 & 50.8 \\
Scale3DVG & 72.4 & 52.0 \\
\hline
\end{tabular*}

\caption{Ablations of key components on ScanRefer.}

\label{tab:ablation}
\end{table}

\subsection{Ablation Studies}

\noindent\textbf{Key Component Ablations}

We conduct ablations on ScanRefer under identical models and settings. We replace the structured cue representation with the raw query throughout the pipeline or at one stage (Scene-level Retrieval, View-level Verification, and Instance-level Selection), and remove View-level Verification or Auxiliary-view Fallback to test premature commitment and error recovery.

\textbf{w/o Cue Disentanglement.} The raw query replaces the structured cue representation throughout all stages.

\textbf{w/o $S_q$ in Scene-level Retrieval.} $V_q$ is replaced with the raw query, while the retrieval settings remain unchanged.

\textbf{w/o $S_q$ in View-level Verification.} The same candidate views and panoramic evidence are retained, but $\{T_q,A_q,R_q,C_q\}$ is replaced with the raw query.

\textbf{w/o $S_q$ in Instance-level Selection.} The reference view is retained, but $\{T_q,A_q,R_q\}$ is replaced with the raw query.

\textbf{w/o View-level Verification.} The top-ranked retrieved view is passed directly to instance-level selection without view-level verification.

\textbf{w/o Auxiliary-view Fallback.} The search stops if the initial reference view contains no acceptable mask, and the retained auxiliary views are not examined.

As shown in Table~\ref{tab:ablation}, removing Cue Disentanglement decreases Acc@0.25/0.50 by 9.6/7.6 percentage points. Replacing $S_q$ with the raw query in Scene-level Retrieval, View-level Verification, or Instance-level Selection reduces Acc@0.25 by 3.2, 2.4, and 1.6 percentage points, respectively. These results demonstrate the benefit of preserving the structured cue representation and reusing the predefined cue subsets at different grounding stages.

Removing View-level Verification causes a larger drop of 12.4/8.0 percentage points in Acc@0.25/0.50, showing that scene-level retrieval alone cannot sufficiently verify all cues. Removing Auxiliary-view Fallback reduces both metrics by 1.2 percentage points, supporting the use of eligible auxiliary views when the initial reference view contains no suitable mask. Further ablations on cue allocation, retrieval, panorama, and 3D anchoring appear in the supplementary.

\noindent\textbf{Stage-wise View Refinement}

We examine whether Scale3DVG progressively retains views with stronger evidence rather than simply reducing view count. Table~\ref{tab:paradigm_refinement} reports statistics before retrieval (\textit{Raw}), after Scene-level Retrieval (\textit{Scene-level}), View-level Verification (\textit{View-level}), and final reference view (\textit{Instance-level}).

Avg. Views denotes the retained-view count; Visible Ratio and HQ Ratio denote the proportions containing the target and belonging to the top-5 views by projected target area, respectively; Top-1 Hit indicates whether the top-ranked or final selected view contains the target.

As shown in Table~\ref{tab:paradigm_refinement}, Scale3DVG progressively narrows the view set while strengthening target evidence: Scene-level Retrieval preserves high-recall candidates, and View-level Verification removes cue-inconsistent views before instance selection, supporting effective cross-scale verification.

\begin{table}[t]
\centering
\setlength{\tabcolsep}{3pt}

\begin{tabular*}{\columnwidth}{@{\extracolsep{\fill}}lcccc}
\hline
Stage & Avg. Views & Visible & HQ Ratio & Top-1 Hit \\
\hline
Raw & 100.5 & 22.9\% & 6.5\% & -- \\
Scene-level & 9.6 & 35.0\% & 11.7\% & 68.4\% \\
View-level & 1.00 & 85.2\% & 51.2\% & 85.2\% \\
Instance-level & 1.00 & 84.8\% & 50.0\% & 84.8\% \\
\hline
\end{tabular*}

\caption{Stage-wise view statistics on ScanRefer.}
\label{tab:paradigm_refinement}
\end{table}

\section{Conclusion}

In this paper, we identify limited-scale visual evidence for language cue verification as a key limitation of existing zero-shot 3D visual grounding methods. To address this issue, we propose Scale3DVG, a progressive cue evaluation framework that keeps complete cues active as grounding narrows. Extensive experiments on ScanRefer and Nr3D demonstrate that Scale3DVG achieves state-of-the-art performance under mainstream zero-shot 3DVG settings, including both more challenging direct-box and OLT-based evaluation. We hope this study provides useful insights for building more reliable language-guided 3D perception systems. In the future, we will explore more adaptive cue scheduling and more efficient visual evidence acquisition for open-world 3D grounding.

\section*{Acknowledgments}

This work was supported by the National Key Research and Development Program of China under Grant 2025YFB4711600, the National Natural Science Foundation of China under Grant 62373298, and the Shaanxi Natural Science Basic Research Program under Grant 2026SYS-SYSZD-106.

\bibliography{aaai2027}

@inproceedings{chen2020scanrefer,
  title={ScanRefer: 3D Object Localization in RGB-D Scans Using Natural Language},
  author={Chen, Dave Zhenyu and Chang, Angel X. and Nie{\ss}ner, Matthias},
  booktitle={European Conference on Computer Vision},
  pages={202--221},
  year={2020}
}

@inproceedings{achlioptas2020referit3d,
  title={{ReferIt3D}: Neural Listeners for Fine-Grained 3D Object Identification in Real-World Scenes},
  author={Achlioptas, Panos and Abdelreheem, Ahmed and Xia, Fei and Elhoseiny, Mohamed and Guibas, Leonidas J.},
  booktitle={European Conference on Computer Vision},
  year={2020}
}

@inproceedings{yang2024llmgrounder,
  title={{LLM}-Grounder: Open-Vocabulary 3D Visual Grounding with Large Language Model as an Agent},
  author={Yang, Jianing and Chen, Xuweiyi and Qian, Shengyi and Madaan, Nikhil and Iyengar, Madhavan and Fouhey, David F. and Chai, Joyce},
  booktitle={IEEE International Conference on Robotics and Automation},
  pages={7694--7701},
  year={2024}
}

@inproceedings{yuan2024zsvg3d,
  title={Visual Programming for Zero-Shot Open-Vocabulary 3D Visual Grounding},
  author={Yuan, Zhihao and Ren, Jinke and Feng, Chun-Mei and Zhao, Hengshuang and Cui, Shuguang and Li, Zhen},
  booktitle={IEEE/CVF Conference on Computer Vision and Pattern Recognition},
  pages={20623--20633},
  year={2024}
}

@inproceedings{li2025seeground,
  title={SeeGround: See and Ground for Zero-Shot Open-Vocabulary 3D Visual Grounding},
  author={Li, Rong and Li, Shijie and Kong, Lingdong and Yang, Xulei and Liang, Junwei},
  booktitle={IEEE/CVF Conference on Computer Vision and Pattern Recognition},
  pages={3707--3717},
  year={2025}
}

@inproceedings{xu2024vlmgrounder,
  title={{VLM}-Grounder: A {VLM} Agent for Zero-Shot 3D Visual Grounding},
  author={Xu, Runsen and Huang, Zhiwei and Wang, Tai and Chen, Yilun and Pang, Jiangmiao and Lin, Dahua},
  booktitle={Conference on Robot Learning},
  year={2024}
}

@inproceedings{he2021transrefer3d,
  title={TransRefer3D: Entity-and-Relation Aware Transformer for Fine-Grained 3D Visual Grounding},
  author={He, Dailan and Zhao, Yusheng and Luo, Junyu and Hui, Tianrui and Huang, Shaofei and Zhang, Aixi and Liu, Si},
  booktitle={ACM International Conference on Multimedia},
  year={2021}
}

@inproceedings{bakr2022look,
  title={Look Around and Refer: 2D Synthetic Semantics Knowledge Distillation for 3D Visual Grounding},
  author={Bakr, Eslam Mohamed and Alsaedy, Yasmeen and Elhoseiny, Mohamed},
  booktitle={Advances in Neural Information Processing Systems},
  year={2022}
}

@inproceedings{zhang2023multi3drefer,
  title={{Multi3DRefer}: Grounding Text Description to Multiple {3D} Objects},
  author={Zhang, Yiming and Gong, ZeMing and Chang, Angel X.},
  booktitle={IEEE/CVF International Conference on Computer Vision},
  pages={15225--15236},
  year={2023}
}

@inproceedings{lin2025seqvlm,
  title={{SeqVLM}: Proposal-Guided Multi-View Sequences Reasoning via {VLM} for Zero-Shot 3D Visual Grounding},
  author={Lin, Jiawen and Bian, Shiran and Zhu, Yihang and Tan, Wenbin and Zhang, Yachao and Xie, Yuan and Qu, Yanyun},
  booktitle={ACM International Conference on Multimedia},
  year={2025}
}

@inproceedings{jin2025spazer,
  title={{SPAZER}: Spatial-Semantic Progressive Reasoning Agent for Zero-Shot 3D Visual Grounding},
  author={Jin, Zhao and Tu, Rong-Cheng and Liao, Jingyi and Sun, Wenhao and Luo, Xiao and Liu, Shunyu and Tao, Dacheng},
  booktitle={Advances in Neural Information Processing Systems},
  year={2025}
}

@inproceedings{huang2026openground,
  title={{OpenGround}: Planning-based Online Perception for Open-World 3D Visual Grounding},
  author={Huang, Wenyuan and Zhang, Zhenyu and Wang, Zhao and Wei, Zhou and Huang, Ting and Zhao, Fang and Yang, Jian},
  booktitle={European Conference on Computer Vision (ECCV)},
  year={2026}
}

@inproceedings{wang2026tab,
  title={Think, Act, Build: An Agentic Framework with Vision Language Models for Zero-Shot {3D} Visual Grounding},
  author={Wang, Haibo and Lin, Zihao and Xu, Zhiyang and Huang, Lifu},
  booktitle={Proceedings of the 2026 Conference on Empirical Methods in Natural Language Processing},
  pages={14935--14953},
  year={2026}
}

@inproceedings{Dai2017ScanNetR3,
  title={ScanNet: Richly-Annotated 3D Reconstructions of Indoor Scenes},
  author={Angela Dai and Angel X. Chang and Manolis Savva and Maciej Halber and Thomas Funkhouser and Matthias Nießner},
  booktitle={Proceedings of the IEEE Conference on Computer Vision and Pattern Recognition (CVPR)},
  year={2017}
}

@misc{bai2025qwen3vl,
  title={{Qwen3-VL} Technical Report},
  author={Shuai Bai and Yuxuan Cai and Ruizhe Chen and Keqin Chen
    and Xionghui Chen and Zesen Cheng and Lianghao Deng and Wei Ding
    and Chang Gao and Chunjiang Ge and Wenbin Ge and Zhifang Guo
    and Qidong Huang and Jie Huang and Fei Huang and Binyuan Hui
    and Shutong Jiang and Zhaohai Li and Mingsheng Li and Mei Li
    and Kaixin Li and Zicheng Lin and Junyang Lin and Xuejing Liu
    and Jiawei Liu and Chenglong Liu and Yang Liu and Dayiheng Liu
    and Shixuan Liu and Dunjie Lu and Ruilin Luo and Chenxu Lv
    and Rui Men and Lingchen Meng and Xuancheng Ren and Xingzhang Ren
    and Sibo Song and Yuchong Sun and Jun Tang and Jianhong Tu
    and Jianqiang Wan and Peng Wang and Pengfei Wang and Qiuyue Wang
    and Yuxuan Wang and Tianbao Xie and Yiheng Xu and Haiyang Xu
    and Jin Xu and Zhibo Yang and Mingkun Yang and Jianxin Yang
    and An Yang and Bowen Yu and Fei Zhang and Hang Zhang
    and Xi Zhang and Bo Zheng and Humen Zhong and Jingren Zhou
    and Fan Zhou and Jing Zhou and Yuanzhi Zhu and Ke Zhu},
  year={2025},
  eprint={2511.21631},
  archivePrefix={arXiv},
  primaryClass={cs.CV}
}

@inproceedings{Radford2021LearningTV,
  title     = {Learning Transferable Visual Models From Natural Language Supervision},
  author    = {Radford, Alec and Kim, Jong Wook and Hallacy, Chris and
               Ramesh, Aditya and Goh, Gabriel and Agarwal, Sandhini and
               Sastry, Girish and Askell, Amanda and Mishkin, Pamela and
               Clark, Jack and Krueger, Gretchen and Sutskever, Ilya},
  booktitle = {Proceedings of the 38th International Conference on Machine Learning},
  series    = {Proceedings of Machine Learning Research},
  volume    = {139},
  pages     = {8748--8763},
  year      = {2021}
}

@inproceedings{Carion2025SAM3S,
  title={{SAM 3}: Segment Anything with Concepts},
  author={Nicolas Carion and Laura Gustafson and Yuan-Ting Hu
    and Shoubhik Debnath and Ronghang Hu and Didac Suris Coll-Vinent
    and Chaitanya Ryali and Kalyan Vasudev Alwala and Haitham Khedr
    and Andrew Huang and Jie Lei and Tengyu Ma and Baishan Guo
    and Arpit Kalla and Markus Marks and Joseph Greer and Meng Wang
    and Peize Sun and Roman R{\"a}dle and Triantafyllos Afouras
    and Effrosyni Mavroudi and Katherine Xu and Tsung-Han Wu
    and Yu Zhou and Liliane Momeni and Rishi Hazra
    and Shuangrui Ding and Sagar Vaze and Francois Porcher
    and Feng Li and Siyuan Li and Aishwarya Kamath
    and Ho Kei Cheng and Piotr Doll{\'a}r and Nikhila Ravi
    and Kate Saenko and Pengchuan Zhang and Christoph Feichtenhofer},
  booktitle={International Conference on Learning Representations},
  year={2026}
}

@inproceedings{Huang2022MVT,
  title     = {Multi-View Transformer for 3D Visual Grounding},
  author    = {Huang, Shijia and Chen, Yilun and Jia, Jiaya and Wang, Liwei},
  booktitle = {Proceedings of the IEEE/CVF Conference on Computer Vision and Pattern Recognition},
  pages     = {15524--15533},
  year      = {2022}
}

@inproceedings{Feng2021FFL3DOG,
  title={Free-Form Description Guided {3D} Visual Graph Network for Object Grounding in Point Cloud},
  author={Feng, Mingtao and Li, Zhen and Li, Qi and Zhang, Liang
    and Zhang, XiangDong and Zhu, Guangming and Zhang, Hui
    and Wang, Yaonan and Mian, Ajmal},
  booktitle={Proceedings of the IEEE/CVF International Conference on Computer Vision (ICCV)},
  pages={3722--3731},
  year={2021}
}

@inproceedings{Wang2024G3LQ,
  title={{G$^3$-LQ}: Marrying Hyperbolic Alignment with Explicit Semantic-Geometric Modeling for {3D} Visual Grounding},
  author={Yuan Wang and Yali Li and Shengjin Wang},
  booktitle={Proceedings of the IEEE/CVF Conference on Computer Vision and Pattern Recognition (CVPR)},
  pages={13917--13926},
  year={2024}
}

@inproceedings{Shi2024ViewpointAware,
  title={Viewpoint-Aware Visual Grounding in 3D Scenes},
  author={Xiangxi Shi and Zhonghua Wu and Stefan Lee},
  booktitle={Proceedings of the IEEE/CVF Conference on Computer Vision and Pattern Recognition (CVPR)},
  pages={14056--14065},
  year={2024}
}

@inproceedings{chen2025interpretable,
title={Interpretable Zero-Shot Learning with Locally-Aligned Vision-Language Model},
author={Chen, Shiming and Duan, Bowen and Khan, Salman and Khan, Fahad Shahbaz},
booktitle={Proceedings of the IEEE/CVF International Conference on Computer Vision (ICCV)},
pages={478--487},
year={2025}
}

@inproceedings{schult2023mask3d,
  title     = {{Mask3D}: Mask Transformer for 3D Semantic Instance Segmentation},
  author    = {Schult, Jonas and Engelmann, Francis and Hermans, Alexander and
               Litany, Or and Tang, Siyu and Leibe, Bastian},
  booktitle = {Proceedings of the IEEE International Conference on Robotics and Automation},
  pages     = {8216--8223},
  year      = {2023}
}

@inproceedings{zhao2021dvgtransformer,
  title={{3DVG-Transformer}: Relation Modeling for Visual Grounding on Point Clouds},
  author={Zhao, Lichen and Cai, Daigang and Sheng, Lu and Xu, Dong},
  booktitle={Proceedings of the IEEE/CVF International Conference on Computer Vision (ICCV)},
  pages={2928--2937},
  year={2021}
}

@inproceedings{guo2025tsp3d,
  title={Text-guided Sparse Voxel Pruning for Efficient 3D Visual Grounding},
  author={Guo, Wenxuan and Xu, Xiuwei and Wang, Ziwei and Feng, Jianjiang and Zhou, Jie and Lu, Jiwen},
  booktitle={Proceedings of the IEEE/CVF Conference on Computer Vision and Pattern Recognition (CVPR)},
  pages={3666--3675},
  year={2025}
}

@inproceedings{jain2022butddetr,
  title={Bottom Up Top Down Detection Transformers for Language Grounding in Images and Point Clouds},
  author={Jain, Ayush and Gkanatsios, Nikolaos and Mediratta, Ishita and Fragkiadaki, Katerina},
  booktitle={Proceedings of the European Conference on Computer Vision (ECCV)},
  year={2022}
}

@inproceedings{wu2023eda,
  title={EDA: Explicit Text-Decoupling and Dense Alignment for 3D Visual Grounding},
  author={Wu, Yanmin and Cheng, Xinhua and Zhang, Renrui and Cheng, Zesen and Zhang, Jian},
  booktitle={Proceedings of the IEEE/CVF Conference on Computer Vision and Pattern Recognition (CVPR)},
  pages={19231--19242},
  year={2023}
}

@inproceedings{jia2024sceneverse,
  title={SceneVerse: Scaling 3D Vision-Language Learning for Grounded Scene Understanding},
  author={Jia, Baoxiong and Chen, Yixin and Yu, Huangyue and Wang, Yan and Niu, Xuesong and Liu, Tengyu and Li, Qing and Huang, Siyuan},
  booktitle={Proceedings of the European Conference on Computer Vision (ECCV)},
  year={2024}
}

@inproceedings{huang2025viewsrd,
  title={{ViewSRD}: {3D} Visual Grounding via Structured Multi-View Decomposition},
  author={Huang, Ronggang and Yang, Haoxin and Cai, Yan and Xu, Xuemiao and Zhang, Huaidong and He, Shengfeng},
  booktitle={Proceedings of the IEEE/CVF International Conference on Computer Vision (ICCV)},
  pages={9726--9736},
  year={2025}
}

@inproceedings{Yuan2025SolvingZ3,
  author    = {Qihao Yuan and Kailai Li and Jiaming Zhang},
  title     = {Solving Zero-Shot 3D Visual Grounding as Constraint Satisfaction Problems},
  booktitle = {Proceedings of the British Machine Vision Conference},
  year      = {2025}
}

@inproceedings{lu2023scaneru,
  title={{ScanERU}: Interactive {3D} Visual Grounding Based on Embodied Reference Understanding},
  author={Lu, Ziyang and Pei, Yunqiang and Wang, Guoqing
    and Yang, Yang and Wang, Zheng and Shen, Heng Tao},
  booktitle={Proceedings of the AAAI Conference on Artificial Intelligence},
  volume={38},
  pages={3936--3944},
  year={2024},
  doi={10.1609/aaai.v38i4.28186}
}

@inproceedings{wang2025augrefer,
  title={AugRefer: Advancing 3D Visual Grounding via Cross-Modal Augmentation and Spatial Relation-based Referring},
  author={Xinyi Wang and Na Zhao and Zhiyuan Han and Dan Guo and Xun Yang},
  booktitle={AAAI Conference on Artificial Intelligence},
  year={2025},
  url={https://api.semanticscholar.org/CorpusID:275570657}
}

@inproceedings{zhang2024crossmodal,

  title={Cross-Modal Match for Language Conditioned 3D Object Grounding},

  author={Yachao Zhang and Runze Hu and Ronghui Li and Yanyun Qu and Yuan Xie and Xiu Li},

  booktitle={AAAI Conference on Artificial Intelligence},

  year={2024},

  url={https://api.semanticscholar.org/CorpusID:268692785}

}

@inproceedings{wang2025liba,
  title={{LIBA}: Language Instructed Multi-granularity Bridge Assistant for {3D} Visual Grounding},
  author={Wang, Yuan and Li, Ya-Li and Wu, Eastman Z. Y. and Wang, Shengjin},
  booktitle={Proceedings of the AAAI Conference on Artificial Intelligence},
  volume={39},
  pages={8114--8122},
  year={2025}
}

@inproceedings{wu2024dataefficient3v,
  title={Data-Efficient 3D Visual Grounding via Order-Aware Referring},
  author={Wu, Tung-Yu and Huang, Sheng-Yu and Wang, Yu-Chiang Frank},
  booktitle={Proceedings of the IEEE/CVF Winter Conference on Applications of Computer Vision},
  pages={3107--3117},
  year={2025}
}

@misc{zheng2025unifiedrs,
  title={Unified Representation Space for {3D} Visual Grounding},
  author={Zheng, Yinuo and Gu, Lipeng and Chen, Honghua and Nan, Liangliang and Wei, Mingqiang},
  year={2025},
  eprint={2506.14238},
  archivePrefix={arXiv},
  primaryClass={cs.CV}
}

@article{yuan2025towardf3,
  title={Toward Fine-Grained 3-D Visual Grounding Through Referring Textual Phrases},
  author={Yuan, Zhihao and Yan, Xu and Li, Zhuo and Li, Xuhao and Guo, Yao and Cui, Shuguang and Li, Zhen},
  journal={IEEE Transactions on Neural Networks and Learning Systems},
  volume={36},
  pages={19411--19422},
  year={2025}
}

@article{liu2025survey,
  title={A Survey on Text-Guided 3-D Visual Grounding: Elements, Recent Advances, and Future Directions},
  author={Liu, Daizong and Liu, Yang and Huang, Wencan and Hu, Wei},
  journal={IEEE Transactions on Neural Networks and Learning Systems},
  volume={36},
  pages={17717--17737},
  year={2025}
}

@inproceedings{liu2025viewongraph,
  title={{View-on-Graph}: Zero-Shot {3D} Visual Grounding via Vision-Language Reasoning on Scene Graphs},
  author={Liu, Yuanyuan and Mei, Haiyang and Zhan, Dongyang and Zhao, Jiayue and Zhou, Dongsheng and Dong, Bo and Yang, Xin},
  booktitle={Proceedings of the AAAI Conference on Artificial Intelligence},
  pages={7386--7394},
  year={2026}
}

@inproceedings{drozdov2026z3d,
    title={{Z}3{D}: Zero-Shot 3{D} Visual Grounding from Images},
    author={Drozdov, Nikita and Lemeshko, Andrey and Gavrilov, Nikita and Konushin, Anton and Rukhovich, Danila and Kolodiazhnyi, Maksim},
    booktitle={Proceedings of the 64th Annual Meeting of the Association for Computational Linguistics (Volume 2: Short Papers)},
    pages={147--154},
    year={2026},
    publisher={Association for Computational Linguistics}
}

\twocolumn[%
  \begin{center}
    {\LARGE\bfseries Supplementary Material\par}
  \end{center}
]
\setcounter{secnumdepth}{2}
\ifdefined\theHfigure
  \renewcommand{\theHfigure}{supp.\arabic{figure}}
  \renewcommand{\theHtable}{supp.\arabic{table}}
\fi

This supplementary material provides additional details and analyses for Scale3DVG. Section~A summarizes the overall inference pipeline. Section~B provides the prompt templates. Section~C reports the model settings and hyperparameters. Section~D presents additional experimental analyses, including ablations, diagnostic analysis, comparisons with concurrent work, controlled VLM comparisons, sensitivity analyses, and inference statistics. Section~E reports qualitative results and failure cases. All details are provided to facilitate reproducibility and further analysis.

\appendix

\setcounter{table}{0}
\renewcommand{\thetable}{S\arabic{table}}

\setcounter{figure}{0}
\renewcommand{\thefigure}{S\arabic{figure}}

\section{Additional Implementation Details}
\label{app:implementation}

\subsection{Overall Inference Pipeline}

Scale3DVG follows a training-free five-component framework. Given a query $q$
and an RGB-D observation sequence, it progressively verifies
language cues across scene-, view-, and instance-level visual evidence before
multi-view 3D anchoring.

\begin{enumerate}
    \item \textbf{Cue Disentanglement.} Scale3DVG parses the query into a structured cue representation $S_q=\{T_q,A_q,R_q,C_q,V_q\}$, where $V_q$ reformulates $\{T_q,A_q,R_q\}$ into a retrieval-oriented visual description.

    \item \textbf{Scene-level Retrieval.} Scale3DVG constructs a high-recall candidate set from valid posed RGB frames using global image-text similarity and local region-cue similarity. It then applies temporal non-maximum suppression and threshold filtering, retaining at most 10 candidate views.

    \item \textbf{View-level Verification.} Scale3DVG evaluates each candidate view with broader visual evidence, including the RGB frame and its panoramic projection, using the original query and the complete cue $\{T_q,A_q,R_q,C_q\}$. It retains views from the three highest distinct score levels among those with scores of at least 3.0, and the VLM selects the best reference view $v_r$ from the retained set. If no view reaches 3.0, Scale3DVG retains the highest-scoring low-confidence views as fallbacks.

    \item \textbf{Instance-level Selection.} In the default direct-box setting, Scale3DVG uses the original query $q$ and the instance-level cue subset $\{T_q,A_q,R_q\}$ to select a reference mask $M_r$ from SAM3 candidates in $v_r$ through VLM reasoning.

    \item \textbf{Multi-view 3D Anchoring.} Scale3DVG back-projects $M_r$ into the reference point cloud $\mathcal{P}_r$ and propagates $\mathcal{P}_r$ to additional views. The propagated point clouds provide geometry-guided priors for identifying corresponding SAM3 masks in additional views. Candidate masks are retained only when their axis-aligned 3D bounding-box IoU with the reference 3D support is at least 0.05, and up to 15 top-ranked additional-view supports are fused. Centroid-guided completion is enabled by default and conditionally applied when valid additional views are available, with fallback to the initial fused point cloud when completion is unavailable or invalid. The fused point cloud is finally converted into the predicted 3D bounding box $\hat{B}_q$.
    
\end{enumerate}

\subsection{Panoramic Context Construction}

Panoramic context is constructed from the aligned ScanNet scene mesh using five 1024-pixel perspective projections (top, left, right, up, and down). For each candidate RGB view, its corresponding image region is highlighted in the panoramic context to indicate the camera's spatial coverage. The resulting projections provide broader evidence for View-level Verification and Instance-level Selection without using ground-truth target annotations.

\subsection{Evaluation Protocols for ScanRefer and Nr3D}

\noindent\textbf{ScanRefer.}
In the direct-box setting, Scale3DVG predicts an axis-aligned 3D bounding box without accessing ground-truth object boxes or instance proposals during inference. Following the ScanRefer evaluation protocol, a prediction is considered correct when its 3D IoU with the ground-truth target box reaches the specified threshold (0.25 or 0.50). Following TAB's Unique/Multiple split, we report Acc@0.25 and Acc@0.50 for the Unique, Multiple, and Overall subsets. In the OLT setting, the predicted target is selected from precomputed Mask3D instance proposals, and accuracy is evaluated using the same 3D IoU thresholds.

\noindent\textbf{Nr3D.}
In the direct-box setting, Scale3DVG predicts a 3D bounding box without accessing ground-truth object proposals or instance IDs during inference. To obtain instance-level accuracy, the predicted box is matched to the ground-truth scene instance with the highest 3D IoU. If all IoUs are zero, the instance with the nearest 3D centroid is selected. The prediction is correct if the matched instance ID equals the target instance ID. Ground-truth instances are used only for evaluation in the direct-box setting.

\section{Prompt Templates}

We provide the prompt templates used in Scale3DVG. For readability, query-, image-, and candidate-dependent content is replaced with placeholders such as \texttt{<QUERY>} and \texttt{<CANDIDATE\_VIEWS>}. In the default direct-box setting, all prompts use only the input query and visual observations available at inference time, without ground-truth object labels, target boxes, or test annotations. In the optional OLT-based setting, object proposals are provided only as candidate inputs for protocol-matched target selection, as described in the experimental settings.

\subsection{Cue Disentanglement Prompt}

This prompt is used in Cue Disentanglement to parse the input query into the structured cue representation $S_q=\{T_q,A_q,R_q,C_q,V_q\}$. The five fields are \texttt{target}, \texttt{attributes}, \texttt{relations}, \texttt{scene\_context}, and \texttt{visual\_query}, corresponding to $T_q$, $A_q$, $R_q$, $C_q$, and $V_q$, respectively.

\begin{quote}
{\small\ttfamily\obeylines
Input:
- Natural language query for 3D visual grounding

Query:
<QUERY>

Task:
Parse the query into the following fields.

Fields:
1. target: the object category or target phrase.
2. attributes: color, material, shape, size, or state.
3. relations: spatial relations, ordering relations, or reference objects.
4. scene\_context: scene-level context explicitly mentioned in the query.
5. visual\_query: a concise visual description for retrieving views that may contain the target.

Rules:
- Identify the actual target object, not merely an anchor or reference object.
- Do not infer scene context that is not explicitly mentioned.
- Preserve attributes and relations needed to distinguish the target.
- Return the result in JSON format.

Output:
\{
"target": "...",
"attributes": ["..."],
"relations": ["..."],
"scene\_context": "...",
"visual\_query": "..."
\}
}
\end{quote}

\subsection{View Scoring and Best-View Selection Prompts}

The View-level Verification stage uses VLM prompts to score candidate views and select a reference view for subsequent Instance-level Selection. These prompts are applied after Scene-level Retrieval produces a compact set of candidate RGB views. Depending on the availability of panoramic context, Scale3DVG uses either single-view or panorama-enhanced scoring. The final reference view is selected from the verified candidates; when none reaches the preferred threshold, Scale3DVG retains the highest-scoring low-confidence candidates as fallbacks.

The following blocks provide prompt specifications.

\subsubsection{Panoramic context view selection.}
When panorama-enhanced mode is enabled, Scale3DVG first selects one auxiliary
panoramic context view from five pre-rendered views: top, left, right, up,
and down. The prompt takes the original query, the structured cue representation, and the five panoramic views as input. The default preference is the top view, unless another view provides clearer evidence for target visibility, spatial relations, or visual attributes.

\begin{quote}
{\small\ttfamily\obeylines
Input:
- Original query
- Structured cue representation
- Five panoramic views: top, left, right, up, down

Task:
Select the panoramic view that best supports view-level verification.

Rules:
- Prefer the top view by default.
- Switch to another view only when it gives clearer evidence for the target, spatial relations, or attributes.
- Prefer views where reference objects and spatial layout are easier to inspect.

Output:
\{
"selected\_view": "top|left|right|up|down",
"reason": "..."
\}
}
\end{quote}

\subsubsection{Single-view candidate scoring.}
Without panoramic context, each candidate RGB view is scored independently.
The prompt uses the candidate view, the original query, and the parsed cues
including target, attributes, relations, and scene context. The scoring
focuses on target visibility, reference-object and spatial-relation consistency, and attribute matching.

\begin{quote}
{\small\ttfamily\obeylines
Input:
- Candidate RGB view
- Original query
- target
- attributes
- relations
- scene\_context

Scoring criteria:
1. Whether the target category is visible.
2. Whether reference objects and spatial relations hold.
3. Whether target attributes match the query.

Score:
0.0: target is not visible.
0.1-1.9: target exists, but context is missing or strongly inconsistent.
2.0-2.9: relations or attributes are clearly wrong.
3.0-3.9: partially matched or ambiguous evidence.
4.0-4.9: highly matched evidence.
5.0: all target-defining cues are satisfied.

Output:
\{
"is\_present": true,
"score": 4.5
\}
}
\end{quote}

\subsubsection{Panorama-enhanced candidate scoring.}
When panoramic context is available, Scale3DVG scores each candidate view using two
visual inputs: the current candidate RGB view and the selected panoramic view
with the camera-frame region highlighted. The highlighted region shows the
spatial coverage of the candidate view in the panoramic context. This branch
uses the structured cue representation to judge whether the candidate view contains target-relevant evidence. The same 0--5 scoring rubric as in the single-view candidate-scoring prompt is used; the panoramic view provides additional spatial context without changing the score definition.

\begin{quote}
{\small\ttfamily\obeylines
Input:
- Candidate RGB view
- Panoramic context view with highlighted camera-frame region
- Structured cue representation

Task:
Score whether the candidate view contains evidence that satisfies the target-defining cues.

Consider:
1. Target visibility in the candidate view.
2. Spatial context from the panoramic view.
3. Consistency with attributes and relations.

Output:
\{
"is\_present": true,
"score": 4.5
\}
}
\end{quote}

\subsubsection{Final reference-view selection.}
After all candidate views are scored, Scale3DVG retains views from the three highest distinct score levels among those satisfying $\rho_i\ge\tau_{\mathrm{reason}}$, where $\tau_{\mathrm{reason}}=3.0$. A single remaining candidate is selected directly, whereas multiple candidates are compared using the best-view selection prompt.

The standard selection prompt takes multiple candidate views, the original
query, the structured cue representation, and the number of candidates as input. The selected view should provide a clear and complete target observation, make reference objects and spatial relations easy to verify, and show target attributes such as color, shape, and state clearly.

\begin{quote}
{\small\ttfamily\obeylines
Input:
- Candidate RGB views
- Original query
- Structured cue representation
- Number of candidate views

Task:
Select the best reference view for mask generation.

Prefer the view where:
1. the target is complete, clear, and salient.
2. the target is less occluded.
3. reference objects are visible.
4. spatial relations are easy to verify.
5. attributes such as color, shape, and state are clear.

Output:
\{
"selected\_index": 0,
"reason": "..."
\}
}
\end{quote}

\subsection{Mask Selection Prompts}

The Instance-level Selection stage uses VLM prompts to select the target mask from SAM3 candidates in the reference view. The candidate masks are visualized as hollow contours with numeric IDs. Scale3DVG first applies structured candidate scoring and uses an ID-only fallback only when the preceding selection attempts do not reliably identify a unique target mask. The following blocks provide condensed prompt specifications.

\noindent\textbf{Structured mask selection.}
When no panoramic context image is available, Scale3DVG uses a structured
mask-selection prompt on the reference view. The prompt takes the ID-annotated
hollow-mask image, the original query, the target class, attributes, filtered
relations, and ignored or down-weighted absolute-direction relations as
input. Each mask ID is evaluated independently. The mask colors are used only
to distinguish candidates and must not be treated as object colors. Object
attributes are judged from the original pixels inside the hollow contour.
Visible instance relations are prioritized, while absolute directions such as
east, west, north, and south are ignored or strongly down-weighted. Among
same-category candidates, spatial relations are used as the main
disambiguating evidence. A mask is accepted only when the highest selection
score is at least 4.0; otherwise, the prompt returns \texttt{target\_id=-1}.

\begin{quote}
{\small\ttfamily\obeylines
Input:
- Reference view with hollow mask contours and numeric IDs
- Original query
- target
- attributes
- relations
- ignored or down-weighted absolute-direction relations

Task:
Select the mask ID that best matches the target object.

Rules:
- Evaluate each mask ID independently.
- Mask colors are only visual markers for IDs.
- Do not treat marker colors as object colors.
- Judge attributes from the original pixels inside the hollow contour.
- Prioritize visible instance relations.
- Ignore or strongly down-weight absolute directions such as east, west, north, and south.
- Use relations as the main evidence to distinguish same-category candidates.
- Score each candidate from 0 to 5.
Score scale:
- 0.0: the candidate does not match the target category.
- 0.1-1.9: the category matches, but required context is missing or the attributes/relations are severely inconsistent.
- 2.0-2.9: the category and reference objects are visible, but the attributes or relations are clearly incorrect.
- 3.0-3.9: the match is partial or ambiguous, or another same-category candidate fits the query better.
- 4.0-4.9: most attributes and verifiable relations are satisfied.
- 5.0: all attributes and verifiable relations are satisfied, and the candidate is the best overall match.
- Accept the best mask only if the highest score is at least 4.0.
- If no candidate satisfies the query, return target\_id = -1.

Output:
\{
"target\_id": 1,
"selection\_score": 4.5,
"candidates": [
  \{
  "id": 0,
  "score": 2.0,
  "reason": "..."
  \},
  \{
  "id": 1,
  "score": 4.5,
  "reason": "..."
  \}
],
"reason": "..."
\}
}
\end{quote}

\subsubsection{Panorama-enhanced structured mask selection.}
When SAM3 returns multiple masks and panorama-enhanced inputs are available,
Scale3DVG uses a panorama-enhanced mask-selection prompt. This prompt takes three
visual inputs: the original reference view, the hollow mask-ID annotation image,
and a panoramic projection image. The original view is used to judge color,
material, texture, and shape. The mask-ID annotation image defines the
candidate instances and their numeric IDs. The panoramic projection image
provides additional spatial evidence by showing the camera-frame region in the
global scene context. The final target ID is still selected from the mask-ID
annotation image. The highest candidate score must also reach 4.0 to accept the selected mask. The same 0--5 scoring rubric as in the standard structured
mask-selection prompt is used.

\begin{quote}
{\small\ttfamily\obeylines
Input:
- Original reference view
- Hollow mask-ID annotation image
- Panoramic projection image with highlighted camera-frame region
- Original query
- target
- attributes
- relations
- ignored or down-weighted absolute-direction relations

Task:
Select the target mask ID using local appearance and panoramic spatial context.

Rules:
- Use the original view to judge color, material, texture, and shape.
- Use the mask-ID image to map each candidate instance to its numeric ID.
- Use the panoramic projection image only as additional spatial evidence.
- The final ID must come from the mask-ID annotation image.
- For middle or center relations, rely on physical spatial layout rather than the 2D image center.
- Ignore or strongly down-weight absolute directions such as east, west, north, and south.
- Score each candidate from 0 to 5.
- Accept the best mask only if the highest score is at least 4.0.
- If no candidate satisfies the query, return target\_id = -1.

Output:
\{
"target\_id": 1,
"selection\_score": 4.5,
"candidates": [
  \{
  "id": 0,
  "score": 2.0,
  "reason": "..."
  \},
  \{
  "id": 1,
  "score": 4.5,
  "reason": "..."
  \}
],
"reason": "..."
\}
}
\end{quote}

\subsubsection{Structured-output retry.}

To improve robustness against incomplete VLM responses, Scale3DVG requests
structured outputs containing candidate-level scores, mask IDs, and selection
results when the initial response does not follow the required format.

\subsubsection{ID-only fallback mask selection.}
If structured scoring cannot reliably determine a unique target mask, Scale3DVG uses an ID-only fallback prompt as a late-stage VLM arbitration step. The standard fallback uses the hollow mask-ID annotation image, the original query, and the filtered structured query. The panorama-enhanced fallback additionally uses the original reference view and the panoramic projection image. These fallback prompts check the target category, attributes, and spatial relations, but return only one ID. If no candidate satisfies the cues, the prompt returns \texttt{ID: -1}. No score or explanation is required.

\begin{quote}
{\small\ttfamily\obeylines
Input:
- Hollow mask-ID annotation image
- Original query
- Structured cue representation

Task:
Select the single best mask ID that matches the target.

Rules:
- Check category, attributes, and spatial relations.
- Select only one ID.
- If no candidate satisfies the query, return ID: -1.
- Return only the ID.

Output:
ID: 2
}
\end{quote}

\begin{quote}
{\small\ttfamily\obeylines
Panorama-enhanced fallback input:
- Original reference view
- Hollow mask-ID annotation image
- Panoramic projection image
- Original query
- Structured cue representation

Task:
Use the original view for appearance, the mask-ID image for ID selection,
and the panoramic projection image for spatial context.

Output:
ID: 2
}
\end{quote}

\section{Hyperparameters and Model Settings}

We summarize the key model settings and inference hyperparameters used in
Scale3DVG.

\subsection{Model Settings}

Table~\ref{tab:model_settings} summarizes the default models and key settings
used in Scale3DVG.

\begin{center}
\small
\begin{tabular*}{\columnwidth}{@{\extracolsep{\fill}}p{0.45\columnwidth}p{0.45\columnwidth}}
\hline
Component & Default Setting \\
\hline

Cue Disentanglement &
DeepSeek-V3.2 API with temperature 0.0. \\

Scene-level Retrieval &
CLIP ViT-L/14@336. \\

View-level Verification &
Qwen3-VL-32B-Instruct with deterministic decoding. \\

Instance-level Selection &
SAM3 and Qwen3-VL-32B-Instruct. \\

\hline
\end{tabular*}

\captionof{table}{Default model settings of Scale3DVG.}
\label{tab:model_settings}
\end{center}

\subsection{Cue Disentanglement}

Table~\ref{tab:analyze_settings} summarizes the key settings for Cue Disentanglement.

\begin{center}
\small
\begin{tabular*}{\columnwidth}{@{\extracolsep{\fill}}p{0.42\columnwidth}p{0.44\columnwidth}}
\hline
Parameter & Value \\
\hline
Parsing model & DeepSeek-V3.2 API \\
Decoding temperature & 0.0 \\
\hline
\end{tabular*}
\captionof{table}{Key settings for Cue Disentanglement.}
\label{tab:analyze_settings}
\end{center}

\subsection{Scene-level Retrieval}

Table~\ref{tab:locate_settings} summarizes the key hyperparameters used in
Scene-level Retrieval.

\begin{center}
\small
\begin{tabular*}{\columnwidth}{@{\extracolsep{\fill}}p{0.52\columnwidth}p{0.34\columnwidth}}
\hline
Parameter & Value \\
\hline
CLIP backbone & ViT-L/14@336 \\
Local grid & $4\times4$ \\
Local/global score weights & 0.7 / 0.3 \\
OT entropy regularization & 0.05 \\
Temporal NMS window & 3 frames \\
Retrieval-score threshold & 0.15 \\
Maximum candidate views & 10 \\
\hline
\end{tabular*}

\captionof{table}{Key hyperparameters for Scene-level Retrieval.}
\label{tab:locate_settings}
\end{center}

\subsection{View-level Verification}

Table~\ref{tab:reason_settings} summarizes the key hyperparameters used for
View-level Verification.

\begin{center}
\small
\begin{tabular*}{\columnwidth}{@{\extracolsep{\fill}}p{0.60\columnwidth}p{0.30\columnwidth}}
\hline
Parameter & Value \\
\hline
Reasoning threshold $\tau_{\mathrm{reason}}$ & 3.0 \\
\hline
\end{tabular*}

\captionof{table}{Key hyperparameters for View-level Verification.}
\label{tab:reason_settings}
\end{center}

The reasoning threshold $\tau_{\mathrm{reason}}$ is set to 3.0 for candidate-view filtering based on VLM scores.

\subsection{Instance-level Selection}

Table~\ref{tab:instance_settings} summarizes the key
hyperparameters used for Instance-level Selection.

\begin{center}
\small
\begin{tabular*}{\columnwidth}{@{\extracolsep{\fill}}p{0.52\columnwidth}p{0.34\columnwidth}}
\hline
Parameter & Value \\
\hline
SAM3 mask threshold & 0.5 \\
Mask acceptance threshold $\tau_{\mathrm{mask}}$ & 4.0 \\
Panorama enhancement condition & $N_{\mathrm{mask}}>1$ \\
\hline
\end{tabular*}
\captionof{table}{Key hyperparameters for Instance-level Selection.}
\label{tab:instance_settings}
\end{center}

The panorama enhancement condition is activated when $N_{\mathrm{mask}}>1$, where $N_{\mathrm{mask}}$ denotes the number of SAM3 candidate masks in the reference view.

\subsection{Multi-view 3D Anchoring}

Table~\ref{tab:anchor_settings} summarizes the key hyperparameters used for Multi-view 3D Anchoring.

\begin{center}
\small
\begin{tabular*}{\columnwidth}{@{\extracolsep{\fill}}p{0.52\columnwidth}p{0.34\columnwidth}}
\hline
Parameter & Value \\
\hline
Projection occlusion tolerance & 0.1 m \\
3D AABB IoU threshold & 0.05 \\
Fusion budget $M_{\mathrm{aux}}$ & 15 \\
\hline
\end{tabular*}
\captionof{table}{Key hyperparameters for Multi-view 3D Anchoring.}
\label{tab:anchor_settings}
\end{center}

Here, $M_{\mathrm{aux}}$ denotes the maximum number of additional-view supports fused during multi-view 3D anchoring.

Centroid-guided completion is enabled by default but applied conditionally after initial multi-view fusion. We first estimate the target centroid from the fused 3D points and project it into additional valid RGB-D views. Completion is performed only when the projected centroid is within the image boundary and visible without occlusion according to the depth map. SAM3 then generates candidate masks, and the mask containing the projected centroid is selected for 3D back-projection and fusion. If no valid view or corresponding mask is found, the initial IoU-fused point cloud is retained without modification.

\section{Additional Experimental Analysis}
\label{app:additional_exp}

\subsection{Additional Ablation Studies}

The main paper evaluates structured cue representation, View-level Verification, and Auxiliary-view Fallback. Here, we provide additional ablations on Local-region Similarity, Panoramic Projection, Adaptive Panorama Selection, Multi-view Geometry, Centroid-guided Completion, and All cues scheduling. We also include a Raw-query Direct Grounding Baseline that uses the same pretrained models as Scale3DVG but removes Cue Disentanglement,  Local-region Similarity, View-level Verification, Auxiliary-view Fallback, and Multi-view Geometry. All variants are evaluated on ScanRefer under the same direct-box setting and evaluation protocol as the main paper.

\begin{center}
\small
\begin{tabular*}{\columnwidth}
{@{\extracolsep{\fill}}p{0.58\columnwidth}cc}
\hline
Variant & Acc@0.25 & Acc@0.50 \\
\hline
Scale3DVG & 72.4 & 52.0 \\
Raw-query Direct Grounding Baseline & 39.2 & 19.6 \\
w/o Local-region Similarity & 68.8 & 48.0 \\
w/o Panoramic Projection & 69.6 & 50.4 \\
w/o Adaptive Panorama Selection & 71.6 & 51.2 \\
w/o Multi-view Geometry & 56.4 & 38.0 \\
w/o Centroid-guided Completion & 72.0 & 54.8 \\
All Cues at All Stages & 66.8 & 48.0 \\
\hline
\end{tabular*}
\captionof{table}{Additional ablations on ScanRefer.}
\label{tab:additional_ablation}
\end{center}

\textbf{Raw-query Direct Grounding Baseline.}
This baseline uses the same RGB-D inputs and pretrained models as Scale3DVG, but directly processes the raw query without Cue Disentanglement or View-level Verification. It ranks all valid views using global CLIP similarity with the raw query, selects the top-ranked view, chooses a SAM3 mask using the same raw query, and obtains the final 3D box through single-view depth back-projection. Its substantially lower performance shows that Scale3DVG's gains cannot be explained merely by using the same pretrained models.

\textbf{w/o Local-region Similarity.}
This variant retains the structured cue representation, but ranks valid views using only complete-frame CLIP similarity under the same candidate-view budget. Unlike \textit{w/o $S_q$ in Scene-level Retrieval} in the main paper, which changes the retrieval text, this variant removes Local-region Similarity while preserving the remaining retrieval settings.

\textbf{w/o Panoramic projection.}
This variant removes panoramic projections from both View-level Verification and Instance-level Selection. Acc@0.25 decreases from 72.4 to 69.6, and Acc@0.50 decreases from 52.0 to 50.4, showing that a single RGB view may provide insufficient visual evidence for verifying language cues that depend on broader spatial and contextual information.

\textbf{w/o Adaptive Panorama Selection.}
This variant retains panoramic context but always uses the top-view (directly above) panoramic image instead of selecting the most suitable panorama. Its moderate performance drop shows that panorama selection provides an additional benefit over using a fixed panoramic context.

\begin{figure}[t]
\centering
\includegraphics[width=\linewidth]{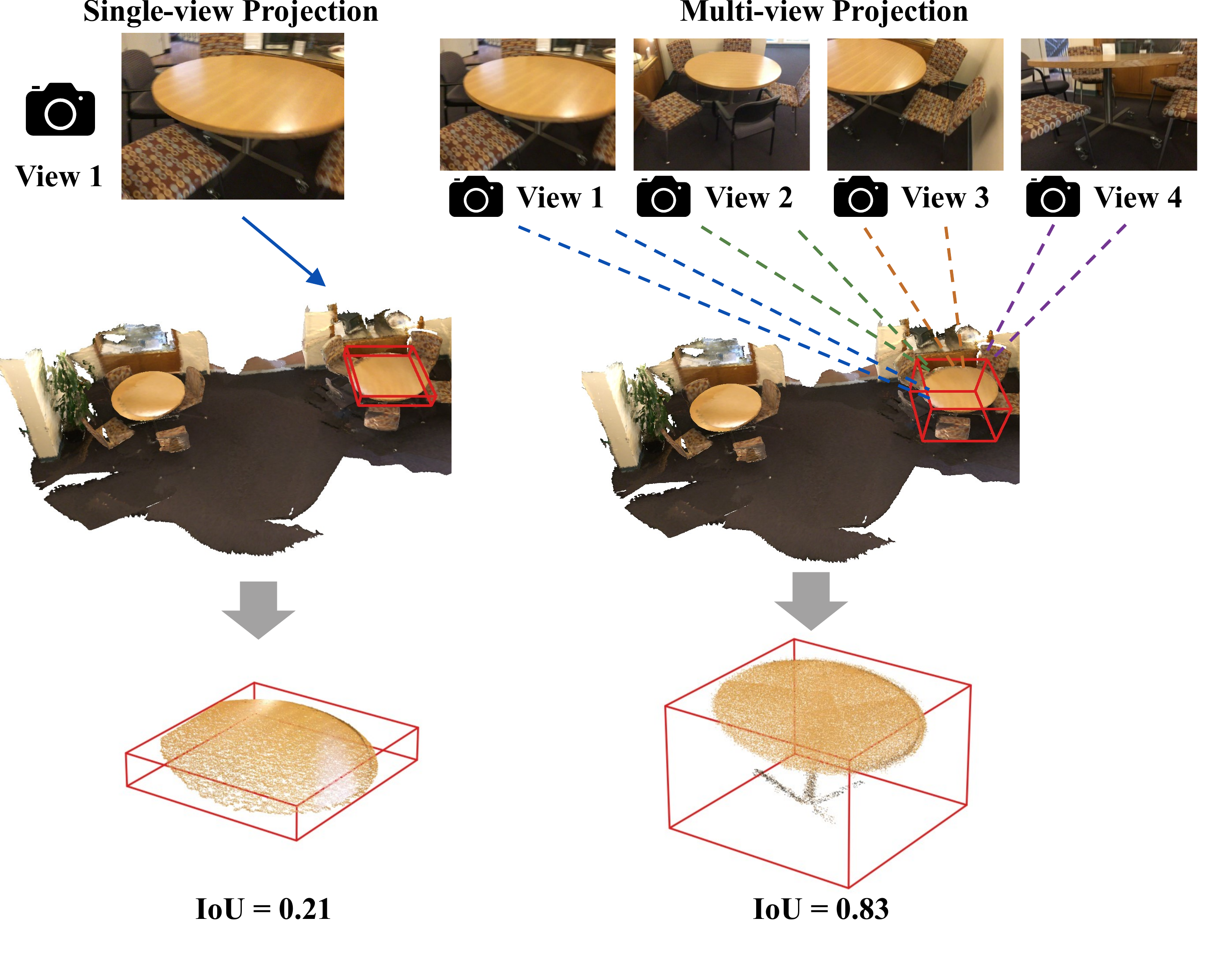}
\caption{Comparison between single-view back-projection and
Multi-view Geometry. Multi-view Geometry provides more complete
target point support for 3D box estimation.}
\label{fig:supp_multi_frame_reconstruction}
\end{figure}

\textbf{w/o Multi-view Geometry.}
This variant removes cross-view reprojection and point-cloud fusion. The final 3D box is obtained solely from single-view depth back-projection of the selected reference mask. As shown in Table~\ref{tab:additional_ablation}, removing Multi-view Geometry causes a substantial performance drop, from 72.4/52.0 to 56.4/38.0 in Acc@0.25/0.50. This result shows that a semantically selected 2D mask still requires geometric support from additional views for reliable 3D anchoring. Figure~\ref{fig:supp_multi_frame_reconstruction} further illustrates that Multi-view Geometry provides more complete target point support than single-view back-projection.

\textbf{w/o Centroid-guided Completion.}
This variant directly uses the initially fused point support without Centroid-guided Completion. Removing Centroid-guided Completion slightly decreases Acc@0.25 but improves Acc@0.50, suggesting a trade-off between target coverage and localization precision. While completion can recover missing target support across views, it may also introduce additional boundary expansion during point fusion. Therefore, Centroid-guided Completion serves as a coverage-oriented refinement that improves reconstruction completeness in challenging cases rather than uniformly improving all localization metrics.

\textbf{All Cues at All Stages.}
This variant tests strict all-cue verification across Scene-level Retrieval, View-level Verification, and Instance-level Selection. At each stage, all cues participate equally in CLIP similarity computation, scoring, candidate view filtering, and candidate mask ranking. The source RGB-D observations, pretrained models, and evaluation protocol are unchanged, although the retrieved candidates can differ under the modified scoring policy. This strict variant achieves 66.8/48.0 Acc@0.25/Acc@0.50, compared with 72.4/52.0 for the default Scale3DVG. These results support the effectiveness of stage-specific cue allocation in cross-scale cue verification, rather than simply using more language cues at each stage.

Overall, these experiments complement the ablations in the main paper by further analyzing the necessity of direct grounding, retrieval design, panoramic context, multi-view 3D anchoring, and cue scheduling strategies. The Raw-query Direct Grounding Baseline shows that Scale3DVG's gains cannot be attributed merely to its pretrained models. Local-region similarity improves the retrieval of locally relevant target evidence, while Panoramic Projection provides broader visual evidence for verifying spatial relations and scene context. Multi-view Geometry is essential for converting the selected 2D mask into a reliable 3D box. Adaptive Panorama Selection provides a moderate additional benefit, while Centroid-guided Completion introduces a trade-off between target coverage and localization precision. Finally, the cue scheduling experiments show that stage-specific cue subsets provide a more explicit alignment between language cues and the visual evidence available at different scales.

\subsection{Automatic Diagnostic Analysis}

We further analyze how structured cue preservation and progressive verification affect typical failure patterns on ScanRefer. For reproducibility, the diagnostic categories are automatically derived from logged predictions using predefined rules rather than manual annotation. We categorize only failed cases with final target IoU$<0.25$, and each failed case is assigned to one primary category following the priority order in Table~\ref{tab:failure_rule}. The rates in Table~\ref{tab:failure_diag} are computed over all sampled queries.

The reference view denotes the final view used for mask selection and 3D anchoring. When the view initially selected by View-level Verification does not yield an acceptable mask, Scale3DVG may use a retained auxiliary view as the final reference view. The analysis uses a fixed sample of $N=250$ ScanRefer queries.

Here, w/o Cue Disentanglement replaces the structured cue representation $S_q$ with the raw query throughout the pipeline. All downstream procedures, including Scene-level Retrieval, View-level Verification, auxiliary-view fallback, Instance-level Selection, and Multi-view 3D Anchoring, remain unchanged. This comparison therefore isolates the effect of constructing and persistently using structured cues.

\begin{center}
\small
\setlength{\tabcolsep}{3pt}
\begin{tabular*}{\columnwidth}{@{\extracolsep{\fill}}p{0.35\columnwidth}p{0.59\columnwidth}}
\hline
Diagnostic category & Automatic assignment rule \\
\hline
Target not visible in ref. view
& Among failed cases, the final reference view does not provide visible evidence of the ground-truth target. \\
Same-class wrong instance
& Among the remaining target-visible failures, the ground-truth instance with the highest IoU to the predicted box is a non-target instance from the same category as the target, with IoU $\geq 0.05$. \\
Cross-class wrong instance
& Among the remaining target-visible failures, the ground-truth instance with the highest IoU to the predicted box is a non-target instance from a different category, with IoU $\geq 0.05$. \\
Residual localization failure
& Remaining target-visible failures, including insufficient target localization accuracy, background predictions, or predictions in unannotated regions. \\
\hline
\end{tabular*}
\captionof{table}{Automatic primary failure-category assignment rules for diagnostic analysis.}
\label{tab:failure_rule}
\end{center}

\begin{center}
\small
\setlength{\tabcolsep}{3pt}
\begin{tabular*}{\columnwidth}{@{\extracolsep{\fill}}lcc}
\hline
Diagnostic category & \textit{w/o Disentanglement} & Scale3DVG \\
\hline
Target not visible in ref. view & 18.8\% & 13.6\% \\
Same-class wrong instance & 6.8\% & 5.6\% \\
Cross-class wrong instance & 2.0\% & 2.4\% \\
Residual localization failure & 9.6\% & 6.0\% \\
\hline
Total failures & 37.2\% & 27.6\% \\
\hline
\end{tabular*}
\captionof{table}{Automatic diagnostic rates over all sampled ScanRefer queries. Failed cases are identified by final IoU$<0.25$, and each failed case is assigned one primary category.}
\label{tab:failure_diag}
\end{center}

As shown in Table~\ref{tab:failure_diag}, preserving and progressively using $S_q$ reduces the total failure rate from 37.2\% to 27.6\%, corresponding to the Acc@0.25 improvement from 62.8\% to 72.4\%. It reduces target-invisible reference views from 18.8\% to 13.6\%, same-class wrong-instance errors from 6.8\% to 5.6\%, and residual localization failures from 9.6\% to 6.0\%. Cross-class wrong-instance errors remain nearly unchanged at 2.0\% and 2.4\%, respectively. Because w/o Cue Disentanglement keeps the downstream grounding pipeline unchanged after query processing, these changes more directly reflect the effect of structured cue representation. Overall, the results provide diagnostic evidence that preserving and propagating structured cues improves grounding reliability.

\subsection{Comparison with Concurrent Work}
\label{app:preprint_comparison}

The main paper includes published or accepted baselines, including OpenGround. For completeness, we additionally compare Scale3DVG with TAB, a concurrent work. As shown in Tables~\ref{tab:preprint_scanrefer} and~\ref{tab:preprint_nr3d}, this broader comparison does not change the main conclusion: Scale3DVG remains the best-performing zero-shot method on the evaluated Overall metrics.

On ScanRefer under TAB's proposal-matched protocol, Scale3DVG outperforms TAB on the Overall metrics by 2.4 percentage points in Acc@0.25 and 3.6 percentage points in Acc@0.50. On Nr3D, Scale3DVG improves the Overall accuracy over TAB by 4.0 percentage points. The post-hoc proposal matching protocol in Table~\ref{tab:preprint_scanrefer} is adopted only to reproduce TAB's reported evaluation setting and is distinct from the OLT-based evaluation in the main paper. 

Although TAB achieves higher Unique Acc@0.25 on ScanRefer, Scale3DVG performs better on the Multiple subset and Overall metrics. TAB relies on category-based detection for initial filtering, which may discard relevant contextual evidence. In contrast, Scale3DVG progressively verifies language cues across visual scales before final instance selection, which may help distinguish same-category distractors.

\begin{table*}[t]
\centering
\small
\setlength{\tabcolsep}{1mm}

\begin{tabular*}{\textwidth}{@{\extracolsep{\fill}}lcc|cc|cc|cc}
\hline
\multirow{2}{*}{Method} & \multirow{2}{*}{LLM/VLM} & \multirow{2}{*}{OLT} &
\multicolumn{2}{c|}{Unique} & \multicolumn{2}{c|}{Multiple} & \multicolumn{2}{c}{Overall} \\
& & & Acc@0.25 & Acc@0.50 & Acc@0.25 & Acc@0.50 & Acc@0.25 & Acc@0.50 \\
\hline
TAB & Qwen3-VL-32B & No (PM) & \textbf{90.2 (90.2)} & 57.6 (77.2) & 60.1 (60.8) & 39.9 (52.5) & 71.2 (71.6) & 46.4 (61.6) \\
\textbf{Scale3DVG (ours)} & Qwen3-VL-32B & No (PM) & 87.0 (88.0) & \textbf{65.2 (78.3)} & \textbf{63.9 (65.8)} & \textbf{44.3 (57.6)} & \textbf{72.4 (74.0)} & \textbf{52.0 (65.2)} \\
\hline
\textbf{Gain}
& -- & --
& \textbf{-3.2 (-2.2)} & \textbf{+7.6 (+1.1)}
& \textbf{+3.8 (+5.0)} & \textbf{+4.4 (+5.1)}
& \textbf{+1.2 (+2.4)} & \textbf{+5.6 (+3.6)} \\
\hline
\end{tabular*}

\caption{Comparison with concurrent work on ScanRefer. ``OLT'' denotes the object lookup table protocol. Parentheses denote results obtained with post-hoc proposal matching (PM) to follow TAB's reported evaluation setting, which is distinct from the OLT-based evaluation.}
\label{tab:preprint_scanrefer}
\end{table*}

\begin{table*}[t]
\centering
\small
\setlength{\tabcolsep}{1mm}

\begin{tabular*}{\textwidth}{@{\extracolsep{\fill}}lcc|cccc|c}
\hline
Method & LLM/VLM & OLT & Easy & Hard & Dep. & Indep. & Overall \\
\hline
TAB & Qwen3-VL-32B & No & 72.1 & 63.2 & 62.5 & 71.4 & 68.0 \\
\textbf{Scale3DVG (ours)} & Qwen3-VL-32B & No & \textbf{76.5} & \textbf{66.7} & \textbf{69.8} & \textbf{73.4} & \textbf{72.0} \\
\hline
\textbf{Gain}
& -- & --
& \textbf{+4.4}
& \textbf{+3.5}
& \textbf{+7.3}
& \textbf{+2.0}
& \textbf{+4.0} \\
\hline
\end{tabular*}

\caption{Comparison with concurrent work on Nr3D. ``OLT'' denotes an object lookup table.}
\label{tab:preprint_nr3d}
\end{table*}

\subsection{Controlled Comparison with Unified VLM and Input Modality}

To reduce the influence of different VLM backbones, candidate proposals and visual inputs, we further conduct a controlled comparison. We adopt Qwen3-VL-32B as the reasoning model and use as nearly identical candidate proposals and visual inputs for open-source zero-shot baselines, whenever their pipelines support such replacement. All other components follow their corresponding reproduced pipelines. This comparison is not intended to make all methods identical, but to examine whether Scale3DVG's performance gains can be explained primarily by the choice of VLM backbone and input modality. Table~\ref{tab:unified_vlm} summarizes the controlled comparison results.

\begin{center}
\small
\setlength{\tabcolsep}{3pt}
\begin{tabular*}{\columnwidth}
{@{\extracolsep{\fill}}lcccc@{}}
\hline
Method
& \multicolumn{2}{c}{Original VLM}
& \multicolumn{2}{c}{Qwen3-VL-32B} \\
\cline{2-3}\cline{4-5}
& Acc@0.25 & Acc@0.50
& Acc@0.25 & Acc@0.50 \\
\hline
SeeGround
& 44.1 & 39.4 & 48.0 & 41.6 \\
VLM-Grounder
& 51.6 & 32.8 & 41.6 & 36.8 \\
SeqVLM
& 55.6 & 49.6 & 52.4 & 47.2 \\
SPAZER
& 57.2 & 48.8 & 50.0 & 42.0 \\
\textbf{Scale3DVG}
& \textbf{72.4 (72.4)}
& \textbf{52.0 (65.2)}
& \textbf{72.4 (72.4)}
& \textbf{52.0 (65.2)} \\
\hline
\end{tabular*}
\captionof{table}{Controlled comparison with a unified VLM backbone and aligned inputs on the ScanRefer Overall split. For Scale3DVG (ours), values outside and inside parentheses denote
the direct-box and OLT-based settings, respectively.}
\label{tab:unified_vlm}
\end{center}

The Original VLM columns report the published results, whereas the Qwen3-VL-32B columns report our controlled reproductions. Since each method was originally designed with its own prompts and reasoning procedures, directly replacing the VLM and input modality may not always improve performance. This comparison helps distinguish the effect of the VLM choice and input modality from the contribution of the overall pipeline.

\subsection{Sensitivity Analysis}

We further evaluate the sensitivity of Scale3DVG to model scale, candidate-view budget, retrieval hyperparameters, additional-view fusion budget, and VLM scoring thresholds. In each experiment, we vary one factor while keeping the other settings unchanged.

\subsubsection{Model Scale Sensitivity}

We examine whether Scale3DVG's performance primarily depends on the choice and capacity of the VLM backbone. We replace Qwen3-VL-32B-Instruct with Qwen3-VL-8B-Instruct or Qwen2-VL-72B-Instruct in View-level Verification and Instance-level Selection, while keeping the remaining pipeline components and hyperparameters unchanged. All variants are evaluated on the same 250 ScanRefer queries. Table~\ref{tab:sensitivity_model_scale} summarizes the results.

\begin{center}
\small
\begin{tabular*}{\columnwidth}{@{\extracolsep{\fill}}lcc}
\hline
Setting & Acc@0.25 & Acc@0.50 \\
\hline
Qwen3-VL-8B & 66.0 (68.0) & 46.8 (58.8) \\
Qwen3-VL-32B $^\ast$  & 72.4 (72.4) & 52.0 (65.2) \\
Qwen2-VL-72B & 60.0 (58.0) & 41.2 (50.8) \\
\hline
\end{tabular*}
\captionof{table}{Sensitivity analysis on VLM model scale. $^\ast$ denotes the default setting used in the main experiments. The values outside and inside parentheses denote
the direct-box and OLT-based settings, respectively.}
\label{tab:sensitivity_model_scale}
\end{center}

Within the Qwen3-VL family, reducing the backbone from 32B to 8B decreases direct-box Acc@0.25/0.50 from 72.4/52.0 to 66.0/46.8, indicating that model capacity affects grounding performance. Nevertheless, the 8B variant remains effective without task-specific training. Interestingly, Qwen2-VL-72B achieves only 60.0/41.2 despite its larger parameter count. Qwen2-VL and Qwen3-VL differ in both architecture and scale. Overall, these results show that Scale3DVG remains applicable across different VLM backbones.

\subsubsection{Scene-level Retrieval Sensitivity}

We analyze the sensitivity of Scale3DVG to the candidate-view budget and retrieval hyperparameters in Scene-level Retrieval. These parameters control the number and quality of candidate views passed to View-level Verification. We vary the number of candidate views $K$ among $\{5,10,15\}$ to evaluate limited, default, and enlarged candidate-view settings. We also vary the local-region grid resolution and temporal NMS window. Table~\ref{tab:sensitivity_locate} summarizes the results.

\begin{center}
\small
\begin{tabular*}{\columnwidth}{@{\extracolsep{\fill}}p{0.42\columnwidth}ccc}
\hline
Parameter & Value & Acc@0.25 & Acc@0.50 \\
\hline
Candidate views $K$ & 5 & 68.4 & 48.8 \\
Candidate views $K^\ast$ & 10 & 72.4 & 52.0 \\
Candidate views $K$ & 15 & 72.4 & 51.2 \\
\hline
Local grid & $2\times2$ & 69.2 & 49.2 \\
Local grid$^\ast$ & $4\times4$ & 72.4 & 52.0 \\
Local grid & $6\times6$ & 66.0 & 47.2 \\
\hline
Temporal NMS window & 1 & 68.0 & 49.6 \\
Temporal NMS window$^\ast$ & 3 & 72.4 & 52.0 \\
Temporal NMS window & 5 & 68.8 & 49.2 \\
\hline
\end{tabular*}
\captionof{table}{Sensitivity analysis of Scene-level Retrieval hyperparameters. $^\ast$ denotes the default setting used in the main experiments.}
\label{tab:sensitivity_locate}
\end{center}

The candidate-view budget, local-region grid, and temporal NMS window exhibit consistent sensitivity patterns. Reducing $K$ from 10 to 5 decreases performance, indicating insufficient candidate diversity, while increasing $K$ to 15 introduces redundant evidence without further improvement. The $4\times4$ local grid achieves the best performance by balancing spatial granularity and matching robustness, whereas overly coarse or fine grids degrade retrieval quality. Similarly, a moderate NMS window of 3 provides a better balance between temporal diversity and redundancy. These results suggest that Scale3DVG benefits from moderate retrieval granularity and candidate-view diversity.

\subsubsection{Multi-view 3D Anchoring Sensitivity}

We analyze sensitivity to the additional-view fusion budget in Multi-view 3D Anchoring. Here, $M_{\mathrm{aux}}$ denotes the maximum number of fused additional views. Table~\ref{tab:sensitivity_anchor_fusion} summarizes the results.

\begin{center}
\small
\begin{tabular*}{\columnwidth}{@{\extracolsep{\fill}}lccc}
\hline
Parameter & Value & Acc@0.25 & Acc@0.50 \\
\hline
$M_{\mathrm{aux}}$ & 10 & 72.0 & 52.4 \\
$M_{\mathrm{aux}}$ $^\ast$  & 15 & 72.4 & 52.0 \\
$M_{\mathrm{aux}}$ & 20 & 72.8 & 52.4 \\
\hline
\end{tabular*}
\captionof{table}{Sensitivity analysis on the additional-view fusion budget. $^\ast$ denotes the default setting used in the main experiments.}
\label{tab:sensitivity_anchor_fusion}
\end{center}

Performance remains stable across different fusion budgets, with variations within 0.8 and 0.4 percentage points for Acc@0.25 and Acc@0.50, respectively. We therefore use $M_{\mathrm{aux}}=15$ as the default setting, providing a good balance between accuracy and additional-view processing cost.

\subsubsection{Threshold Rationale}

The VLM thresholds are defined according to the fixed scoring rubrics rather than tuned for individual benchmarks. For reference-view selection, $\rho_i \geq 3.0$ indicates that the view provides at least partial support for the query and can therefore be retained as a candidate source of 2D evidence. For mask selection, we use a stricter threshold of 4.0 because an incorrect mask directly corrupts the 3D support during back-projection and multi-view fusion. These thresholds are fixed before evaluation and shared across datasets.

\subsubsection{View-Verification Threshold Sensitivity}

We evaluate the sensitivity of Scale3DVG to the view-verification threshold $\tau_{\mathrm{reason}}$ by testing values of $\{2.0,3.0,4.0\}$ while keeping the mask-selection threshold fixed at 4.0 and all other settings unchanged. Table~\ref{tab:view_threshold_sensitivity} reports the results under both direct-box and PM evaluation protocols.

\begin{center}
\small
\begin{tabular*}{\columnwidth}{@{\extracolsep{\fill}}lcccc}
\hline
$\tau_{\mathrm{reason}}$ & \multicolumn{2}{c}{Direct-box} & \multicolumn{2}{c}{PM} \\
\cline{2-3}\cline{4-5}
& Acc@0.25 & Acc@0.50 & Acc@0.25 & Acc@0.50 \\
\hline
2.0 & 72.4 & 52.0 & 74.0 & 65.2 \\
3.0$^\ast$ & 72.4 & 52.0 & 74.0 & 65.2 \\
4.0 & 72.0 & 52.0 & 73.6 & 64.8 \\
\hline
\end{tabular*}
\captionof{table}{Sensitivity analysis of the view-verification threshold on ScanRefer. $^\ast$ denotes the default setting.}
\label{tab:view_threshold_sensitivity}
\end{center}

The default threshold of 3.0 achieves the highest overall accuracy among the tested configurations, matching the performance obtained with a threshold of 2.0. Increasing the threshold to 4.0 results in only a 0.4-percentage-point decrease in direct-box Acc@0.25, with Acc@0.50 remaining unchanged. Under PM, both accuracy metrics decrease by only 0.4 percentage points. These small performance variations across neighboring thresholds indicate that Scale3DVG is robust to the choice of the view-verification threshold, with the default setting of 3.0 providing consistently strong performance.

\subsubsection{Mask-Selection Threshold Sensitivity}

We evaluate the sensitivity of Scale3DVG to the mask-selection threshold $\tau_{\mathrm{mask}}$ by testing values of $\{3.0,4.0,5.0\}$ while keeping all other settings unchanged. Table~\ref{tab:mask_threshold_sensitivity} reports the results under both direct-box and PM evaluation protocols.

\begin{center}
\small
\begin{tabular*}{\columnwidth}{@{\extracolsep{\fill}}lcccc}
\hline
$\tau_{\mathrm{mask}}$ & \multicolumn{2}{c}{Direct-box} & \multicolumn{2}{c}{PM} \\
\cline{2-3}\cline{4-5}
& Acc@0.25 & Acc@0.50 & Acc@0.25 & Acc@0.50 \\
\hline
3.0 & 70.4 & 50.8 & 71.6 & 63.6 \\
4.0$^\ast$ & 72.4 & 52.0 & 74.0 & 65.2 \\
5.0 & 71.2 & 51.6 & 73.2 & 63.6 \\
\hline
\end{tabular*}
\captionof{table}{Sensitivity analysis of the mask-selection threshold on ScanRefer. $^\ast$ denotes the default setting.}
\label{tab:mask_threshold_sensitivity}
\end{center}

The default threshold of 4.0 achieves the best overall accuracy under both evaluation protocols. Lowering or increasing the threshold leads to moderate performance changes, with absolute variations of at most 2.0 and 1.2 percentage points in direct-box Acc@0.25 and Acc@0.50, respectively, and 2.4 and 1.6 points under PM. The relatively small performance variations across neighboring thresholds suggest that Scale3DVG is relatively robust to the choice of the mask-selection threshold, with the default setting of 4.0 achieving the best overall accuracy among the tested configurations.

\subsection{Inference Statistics of the GPT-4o Variant}

Table~\ref{tab:inference_statistics} reports the inference statistics of the GPT-4o variant of Scale3DVG on ScanRefer. We use \texttt{gpt-4o-2024-08-06} for API inference. Local computation is performed on 4$\times$ RTX 3090 24GB GPUs with Intel Xeon Gold 6226R CPUs and 251 GB RAM. ``Scored views'' denotes the number of views evaluated by the VLM after CLIP pre-filtering. ``View-scoring calls'' counts GPT-4o calls for per-view verification, while ``mask-selection calls'' counts GPT-4o calls for selecting the target mask among candidate masks during Instance-level Selection. API time measures GPT-4o request latency only, whereas end-to-end runtime additionally includes view verification, mask selection, projection, and 3D reconstruction.

\begin{center}
\small
\begin{tabular*}{\columnwidth}{@{\extracolsep{\fill}}lr}
\hline
Metric & Value \\
\hline
Scored views / query & 9.64 \\
View-scoring calls / query & 9.65 \\
Mask-selection calls / query & 1.45 \\
GPT-4o API time / query & 69.82 s \\
End-to-end runtime / query & 171.79 s \\
\hline
\end{tabular*}
\captionof{table}{Inference statistics on ScanRefer using GPT-4o.}
\label{tab:inference_statistics}
\end{center}

\subsection{Inference Statistics of the Qwen3-VL-32B Variant}

The reconstructed mean runtime of the full pipeline is 224.0 s per query. Among the 32 queries triggering Auxiliary-view Fallback, 18 and 12 achieve final 3D IoU thresholds of 0.25 and 0.50, respectively. Cue Disentanglement uses an external API. The reported GPU memory usage during Scene-level Retrieval with SAM3 loaded is 2,923 MB, while the recorded
PyTorch CUDA sums of the per-GPU CUDA reserved-memory peaks were 82.55 GiB for View-level Verification and 76.53 GiB for Instance-level Selection and Multi-view 3D Anchoring, respectively.

\begin{center}
\small
\begin{tabular*}{\columnwidth}{@{\extracolsep{\fill}}lr}
\hline
Metric & Value \\
\hline
\multicolumn{2}{l}{\textit{Full-Pipeline Runtime}} \\
Full-pipeline runtime / query (mean) & 224.0 s \\
\hline
\multicolumn{2}{l}{\textit{Stage-wise Runtime / Query (mean)}} \\
Cue Disentanglement & 6.7 s \\
Scene-level Retrieval & 53.9 s \\
View-level Verification & 54.7 s \\
\shortstack[l]{Instance-level Selection and\\Multi-view 3D Anchoring} & 108.7 s \\
\hline
\multicolumn{2}{l}{\textit{Inference Calls and Reliability}} \\
Scored views / query & 9.64 \\
VLM generation calls / query & 13.20 \\
Mask-selection calls / query & 1.67 \\
SAM3 forward attempts / query & 49.80 \\
Initial mask failure & 35/250 (14.0\%) \\
Auxiliary-view fallback triggered & 32/250 (12.8\%) \\
Auxiliary masks recovered & 24/32 (75.0\%) \\
\shortstack[l]{Final localization correct after fallback\\(IoU $\geq$ 0.25 / 0.50)} & 18/32 / 12/32 \\
\hline
\multicolumn{2}{l}{\textit{GPU Memory}} \\
Scene-level Retrieval (SAM3 loaded) & 2,923 MB \\
View-level (sum of per-GPU reserved peaks) & 82.55 GiB \\
Instance-level (sum of per-GPU reserved peaks) & 76.53 GiB \\
\hline
\end{tabular*}
\captionof{table}{Inference efficiency and reliability statistics of Qwen3-VL-32B on ScanRefer. Full-pipeline runtime is reconstructed across separate runs.}
\label{tab:qwen32b_inference_statistics}
\end{center}

\noindent\textbf{Parallel View Scoring.}
Parallel candidate-view scoring reduces View-level Verification latency from 54.7 s to 38.5 s per query, a reduction of 29.6\%.

\subsection{Failure Analysis of Instance-level Selection and Auxiliary-view Fallback}

We further analyze Instance-level Selection failures and Auxiliary-view Fallback using the same 250 ScanRefer queries. As reported in Table~\ref{tab:qwen32b_fallback}, 35 queries (14.0\%) fail to obtain an acceptable mask from the initial reference view, and Auxiliary-view Fallback is triggered for 32 queries (12.8\% of all queries). Among the triggered cases, 24 (75.0\%) recover an acceptable auxiliary mask.

Among the 32 queries for which Auxiliary-view Fallback is triggered, 18 (56.3\%) and 12 (37.5\%) achieve final 3D IoU thresholds of 0.25 and 0.50, respectively. Among the 24 queries with a recovered auxiliary mask, 17 (70.8\%) and 11 (45.8\%) achieve the corresponding thresholds. One additional query is correctly localized through another fallback path despite not obtaining an acceptable auxiliary mask. The three initial mask failures without an auxiliary-view fallback attempt all remain incorrectly localized.

These results quantify the recovery capability of Auxiliary-view Fallback while distinguishing mask recovery from final grounding success. In particular, obtaining an acceptable auxiliary mask does not guarantee correct 3D localization, and not all successful fallback outcomes can be attributed to auxiliary-mask recovery alone.

\begin{center}
\small
\begin{tabular*}{\columnwidth}{@{\extracolsep{\fill}}lr}
\hline
Metric & Count / Rate \\
\hline
Initial reference-view mask failure & 35/250 (14.0\%) \\
Auxiliary-view Fallback triggered & 32/250 (12.8\%) \\
Acceptable auxiliary mask recovered & 24/32 (75.0\%) \\
Fallback cases with IoU $\geq$ 0.25 & 18/32 (56.3\%) \\
Fallback cases with IoU $\geq$ 0.50 & 12/32 (37.5\%) \\
Recovered-mask cases with IoU $\geq$ 0.25 & 17/24 (70.8\%) \\
Recovered-mask cases with IoU $\geq$ 0.50 & 11/24 (45.8\%) \\
\hline
\end{tabular*}
\captionof{table}{Instance-level Selection failures and Auxiliary-view Fallback outcomes on 250 ScanRefer queries using Qwen3-VL-32B.}
\label{tab:qwen32b_fallback}
\end{center}

\subsection{Query Decomposition Quality}

We conducted a semantic review of all 250 ScanRefer queries, comparing the original expressions with their five parsed fields. All outputs were structurally complete; Table~
\ref{tab:parsing_quality} reports field-level results. We flagged 21 queries with potential errors in cues used by downstream stages. On the mainline direct-box predictions, these queries achieved 66.7\%/52.4\% Acc@0.25/0.50, versus 72.3\%/51.3\% for 224 unflagged, unambiguous queries; five ambiguous queries were excluded from this comparison. This association does not establish that parsing errors caused localization failures.

\begin{center}
\small
\begin{tabular*}{\columnwidth}{@{\extracolsep{\fill}}lr}
\hline
Review criterion & No clear error / 250 \\
\hline
Structurally complete output & 250 \\
Target category faithful to expression & 247 \\
Attributes faithful to expression & 249 \\
Relations and field placement & 234 \\
Broad scene-context description & 248 \\
Visual query preserves target\\ and key constraints & 239 \\
\hline
\end{tabular*}
\captionof{table}{Semantic review of
query decomposition on 250 ScanRefer expressions. Counts denote
queries with no clear issue identified in the stated field;
ambiguous cases were not counted as clear errors.}
\label{tab:parsing_quality}
\end{center}

\subsection{Alternative Unique/Multiple Splits}

We additionally report OLT-based results under the ScanNet18, NYU40, and TAB Unique/Multiple splits. As shown in Table~\ref{tab:alternative_splits}, different category mappings affect subgroup accuracy but leave Overall results unchanged.

\begin{center}
\small
\setlength{\tabcolsep}{2pt}
\begin{tabular*}{\columnwidth}{@{\extracolsep{\fill}}llccc}
\hline
VLM & Split & Unique & Multiple & Overall \\
\hline
\multirow{3}{*}{GPT-4o}
& ScanNet18 & 83.0/78.7 & 67.0/60.1 & 70.0/63.6 \\
& NYU40 & 84.8/81.8 & 64.7/57.1 & 70.0/63.6 \\
& TAB$^\ast$ & 84.8/80.4 & 61.4/53.8 & 70.0/63.6 \\
\hline
\multirow{3}{*}{Qwen3-VL-32B}
& ScanNet18 & 80.9/76.6 & 70.4/62.6 & 72.4/65.2 \\
& NYU40 & 84.8/81.8 & 67.9/59.2 & 72.4/65.2 \\
& TAB$^\ast$ & 84.8/80.4 & 65.2/56.3 & 72.4/65.2 \\
\hline
\end{tabular*}
\captionof{table}{Acc@0.25/0.50 under alternative Unique/Multiple splits on ScanRefer. $^\ast$ denotes the split used in the main paper.}
\label{tab:alternative_splits}
\end{center}

\subsection{Adaptive Decision Mechanism}

We additionally replace fixed VLM scoring thresholds with an adaptive score-ranking mechanism. The resulting direct-box Acc@0.25/0.50 remains unchanged at 72.4/52.0 on ScanRefer, suggesting that Scale3DVG does not strictly depend on fixed scoring thresholds.

\section{Qualitative Results}
\label{app:qualitative}

All qualitative examples in this section are from ScanRefer. Ground-truth boxes are included only for visualization and error analysis, and are not used during Scale3DVG inference.

\subsection{Successful Cases}

\begin{figure*}[t]
\centering
\includegraphics[width=\textwidth]{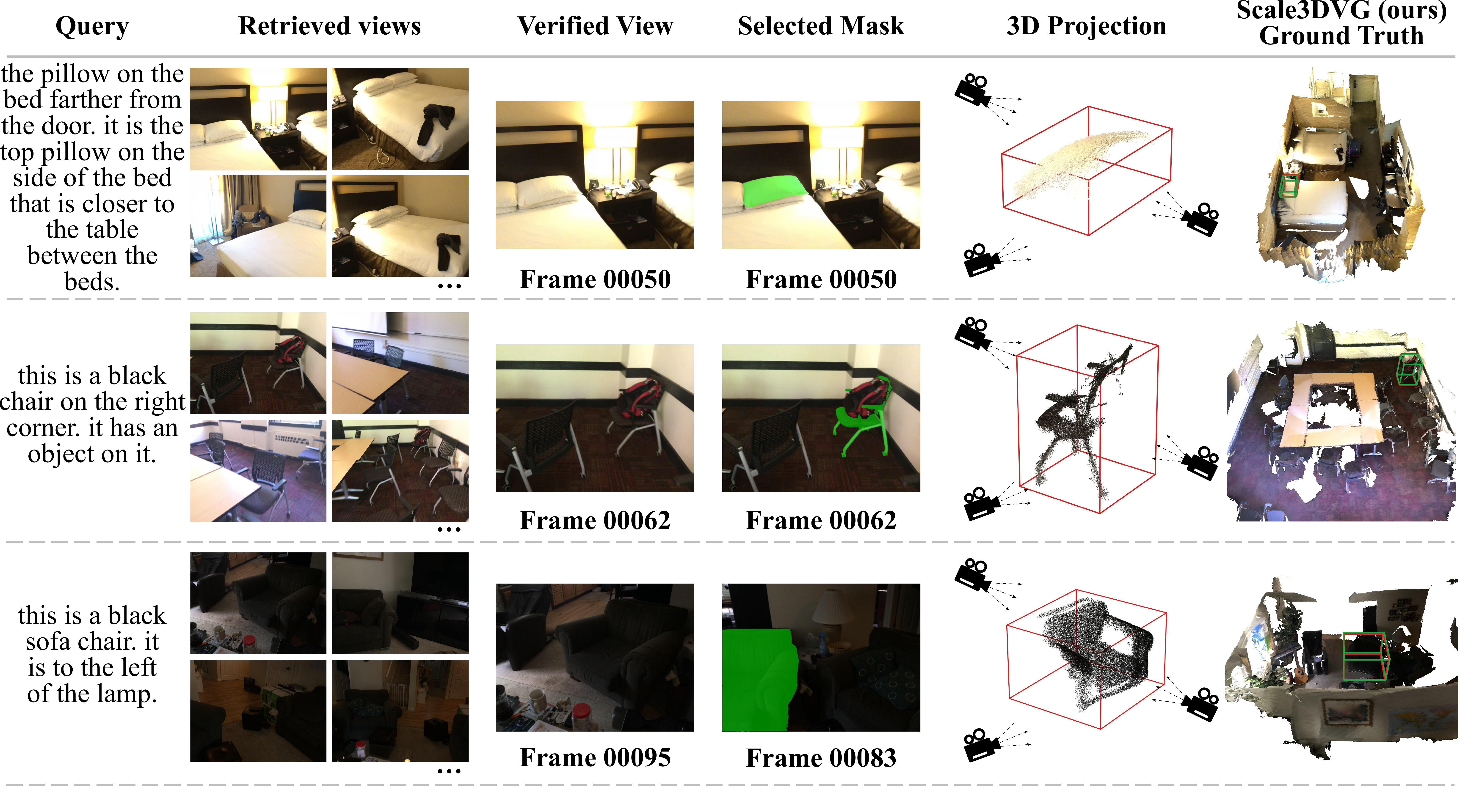}
\caption{Additional successful examples of Scale3DVG on ScanRefer. Each example shows the query, Scene-level Retrieval results, the reference view selected by View-level Verification, the target mask selected by Instance-level Selection, the 3D support reconstruction from Multi-view 3D Anchoring, and the final 3D prediction. Red and green boxes denote the predicted 3D bounding boxes and ground truth boxes, respectively. Ground-truth boxes are shown only for visualization and are not used during inference.}
\label{fig:qual_success}
\end{figure*}

Figure~\ref{fig:qual_success} shows additional successful examples of Scale3DVG on ScanRefer. Each example visualizes the grounding process from Scene-level Retrieval and View-level Verification to Instance-level Selection, Multi-view 3D Anchoring, and final 3D prediction. These examples demonstrate how Scale3DVG progressively verifies target-defining cues across visual scales instead of committing to an object from a single scale. Scene-level Retrieval and View-level Verification identify views that provide sufficient target and contextual evidence, while Instance-level Selection and Multi-view 3D Anchoring further refine the verified 2D evidence into reliable 3D target support.

\subsection{Failure Cases}

\begin{figure*}[t]
\centering
\includegraphics[width=\textwidth]{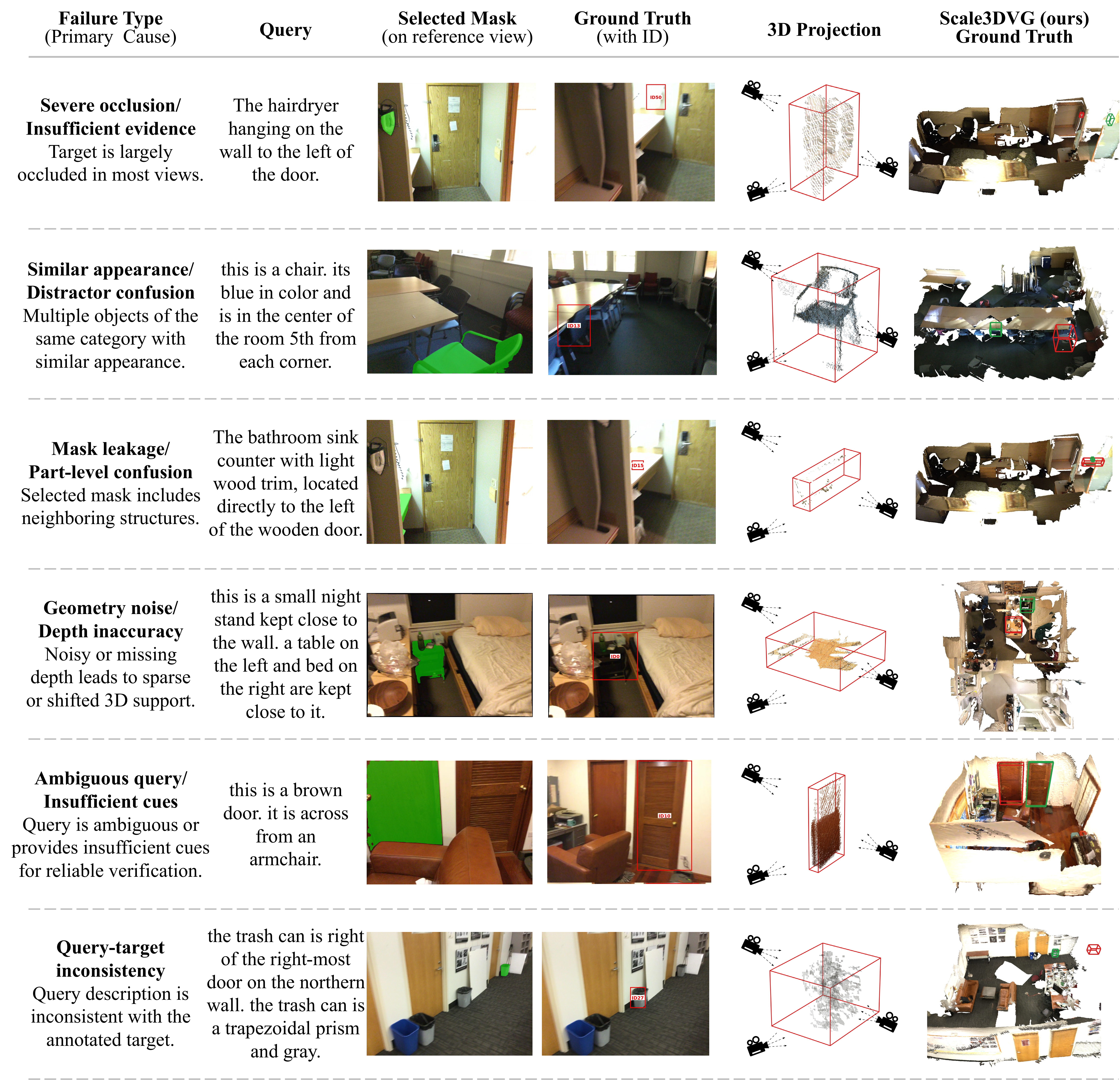}
\caption{Representative failure cases of Scale3DVG on ScanRefer. Failures are categorized by their primary causes, including insufficient visual evidence, distractor confusion, mask selection errors, geometric reconstruction errors, ambiguous queries, and query-target inconsistency. Ground-truth boxes are shown only for visualization and are not used during inference.}
\label{fig:qual_failure}
\end{figure*}

Figure~\ref{fig:qual_failure} summarizes representative failure cases of Scale3DVG on ScanRefer. The failures mainly arise from insufficient visual evidence, distractor confusion, mask selection errors, geometric reconstruction errors, ambiguous queries, and query-target inconsistency. Insufficient visual evidence occurs when the target is severely occluded or lacks sufficient visibility in the selected views. Distractor confusion occurs when multiple objects of the same category have similar appearances, making instance-level discrimination difficult. Mask selection errors occur when the selected mask leaks into neighboring structures or captures incomplete target regions. Geometric reconstruction errors are caused by noisy or missing depth, leading to sparse, shifted, or incomplete 3D support. Ambiguous queries occur when the referring expression is vague or provides insufficient cues for reliable verification. Query-target inconsistency occurs when the query description does not match the annotated target.

In these cases, Scale3DVG may still retrieve relevant views or select plausible masks, but the final 3D prediction can be shifted, over-expanded, incomplete, or committed to a visually similar distractor.

\end{document}